\documentclass[10pt,twocolumn,letterpaper]{article}

\usepackage[pagenumbers]{cvpr}

\usepackage{xspace}
\usepackage{xcolor}
\usepackage{booktabs}
\usepackage{array}
\usepackage{adjustbox}
\usepackage{enumitem}
\usepackage{pifont}

\newcommand{\bench}{INTERVENE\xspace}
\newcommand{\Breal}{\ensuremath{B^{\text{pub}}}\xspace}
\newcommand{\Bsyn}{\ensuremath{B}\xspace}
\newcommand{\Areal}{\ensuremath{A}\xspace}

\newcommand{\Gone}{\textbf{G1}\xspace}
\newcommand{\Gtwo}{\textbf{G2}\xspace}
\newcommand{\Uone}{\textbf{U1}\xspace}
\newcommand{\Utwo}{\textbf{U2}\xspace}
\newcommand{\Uthree}{\textbf{U3}\xspace}

\newcommand{\cmark}{\ding{51}}
\newcommand{\xmark}{\ding{55}}
\newcommand{\pmark}{$\circ$}

\definecolor{cvprblue}{rgb}{0.21,0.49,0.74}
\usepackage[pagebackref,breaklinks,colorlinks,allcolors=cvprblue]{hyperref}

\title{INTERVENE: Benchmarking How Models Understand and Visualize Real-World Urban Interventions}

\author{Luong Tran \qquad Hosam Elgendy \qquad Utkarsh Mall\\
Mohamed bin Zayed University of Artificial Intelligence\\
{\tt\small \{luong.tran, hosam.elgendy, utkarsh.mall\}@mbzuai.ac.ae}\\
{\small Project page: \url{https://intervene-bench.github.io}}
}

\begin{document}

\twocolumn[{%
\renewcommand\twocolumn[1][]{#1}%
\maketitle
\begin{center}
  \centering
  \includegraphics[width=\textwidth]{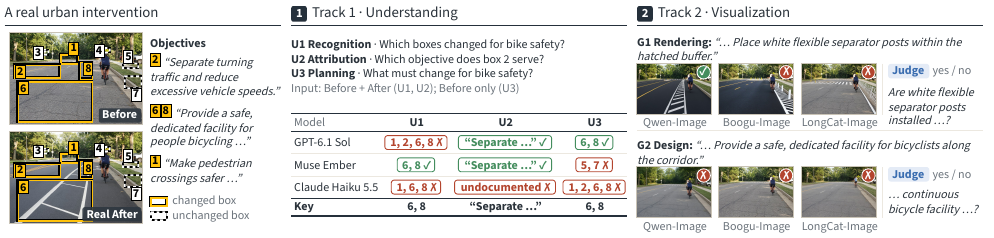}
  \captionof{figure}{
  \emph{Can MLLMs understand and visualize the interventions that achieve a planning goal?}
  We propose \bench, a benchmark that helps us in answering this.
  (Left) An \bench sample is a real intervention: here a street redesign, shown as built next to its Before from the same viewpoint, with the objectives its documentation states and the changes that serve them.
  (Center) Track~1 (Understanding) asks multimodal LLMs (MLLMs) which changes serve which goal.
  (Right) Track~2 (Visualization) asks image editing models to edit the Before from an explicit instruction or from the objective alone; a judge scores each edit with yes/no questions verified by humans.}
  \label{fig:teaser}
\end{center}%
\vspace{1em}
}]

\begin{abstract}

Cities are continually growing.
To adapt to this growth and changing climate, experts keep redesigning them through urban interventions, such as planting trees to reduce urban heat.
Planning these interventions is expensive, and recent advances in multimodal large language models (MLLMs) and generative image models offer the possibility of assisting planners in suggesting and visualizing them.
However, it is unclear whether current models can reason about the relationship between high-level planning objectives and physical changes.
We introduce \bench, a benchmark of 811 samples from 651 urban projects across 55 countries, collected using an agent-assisted pipeline with human verification.
Each sample contains viewpoint-aligned before-and-after images, documented planning objectives, and annotations linking changes to their objectives.
We evaluate two capabilities: \textbf{Understanding}, where MLLMs reason about why changes were made, and \textbf{Visualization}, where image editing models depict interventions from explicit instructions or high-level objectives.
The best of thirteen MLLMs reaches only 54.7\% Exact, averaged over three understanding tasks, while seven of nine image editing models achieve the intended objective in at most 25\% of cases with only the planning goal.
These results show that current models handle the \emph{form} of urban interventions far better than their \emph{purpose}.

\end{abstract}

\section{Introduction}
\label{sec:intro}

Around 45\% of the world's population now lives in cities, and two-thirds of global population growth is projected to occur in them by 2050~\cite{united2025world}.
To accommodate this growth, cities change continuously~\cite{naik2017computer,huang2024citypulse}, and most of these changes are deliberate interventions that authorities and agencies undertake to serve a stated goal.
A municipality that wants to reduce pedestrian injuries or a park agency that desires a cooler playground must agree on \emph{what} to build based on a rationale \emph{why}.

However, planning these interventions is challenging.
Changes to the built environment are often expensive and difficult to reverse once constructed.
As a result, urban interventions typically require extensive planning and discussions among urban planners and local communities.
Proposed changes are often visualized and evaluated before being implemented in the real world~\cite{alkodmany1999using}.
This process can be time-consuming and expensive, and even then, planners may overlook useful alternatives or unintended consequences.
For example, a pedestrian crossing may appear to improve road safety, but without considering vehicle speeds, it may fail to achieve the intended objective.
It would be valuable to have tools that could help planners explore different interventions and visualize their potential outcomes before committing to a particular design.

Recent advances in multimodal large language models (MLLMs) and generative image models offer a promising solution.
MLLMs have shown impressive abilities at image understanding, and reasoning about the physical world~\cite{ding2025understanding,zhao2025urbanvideo} using their broad world knowledge.
These models could potentially suggest interventions for a given urban scene and planning objective.
Similarly, generative image models could visualize these suggestions in the existing urban scene, allowing planners to inspect different possibilities as well as test them with downstream models~\cite{elgendy2026pixels}.
Such systems could serve as an initial source of ideas for planners or help them evaluate their proposed interventions.

However, it is unclear whether current models can reason about the relationship between planning objectives and physical interventions.
For example, adding trees when explicitly instructed to do so is different from deciding to plant trees to reduce urban heat.
Existing visual change benchmarks primarily evaluate what has changed, while image editing benchmarks typically specify what to change.
Neither evaluates whether models can connect the purpose of an intervention to its physical form.
We therefore ask: \emph{Can MLLMs understand why urban interventions are made, and can generative image models visualize interventions from high-level planning objectives?}

To answer these questions, we turn to completed public projects from all over the world, which document both the objectives that motivated an intervention and the physical changes made to achieve them.
However, constructing a benchmark from this is challenging, as project documentation is scattered across sources and languages.
Furthermore, before-and-after images often differ in viewpoint, and linking physical changes to objectives requires careful interpretation.
We therefore develop an agent-assisted data collection pipeline with human-in-the-loop verification at each intermediate step to collect and align images, extract objectives and changes, and verify their relationships.

We introduce \bench (\cref{fig:teaser}), a benchmark of 811 samples from 651 completed projects across 331 cities in 55 countries.
Each sample contains viewpoint-aligned before-and-after images, documented planning objectives, and annotations pairing each individual change to its objectives.
Using the same samples, we evaluate two complementary capabilities: \textbf{Understanding} (Track 1), where MLLMs reason about the relationship between objectives and observed changes, and \textbf{Visualization} (Track 2), where image editing models depict interventions given either explicit instructions or high-level objectives.

We evaluate thirteen MLLMs and nine image editing models on \bench and find that the problem is far from solved.
MLLMs often recognize which regions of a place changed but not why, and often attribute changes to goals the project never pursued.
Editors can carry out the changes they are explicitly told to make, but given only the objective, most fail to design an intervention achieving it.
Across both tracks, current models handle the \emph{form} of an intervention better than its \emph{purpose} (\cref{sec:experiments}). In summary, we contribute:

\begin{itemize}[leftmargin=*,noitemsep,topsep=2pt]
  \item \textbf{\bench}, the first benchmark of real-world urban interventions, built from projects constructed and documented and verified by humans, on which MLLMs and image editing models are evaluated on the same samples;
  \item An \textbf{evaluation protocol} based on human-verified labels: Track~1 answer keys are computed directly from the labels, and Track~2 edits are scored by an MLLM judge with yes/no checklists that humans verified against the project's documentation and photographs;
  \item An evaluation of thirteen MLLMs and nine image editors, with analyses showing that every input of a Track~1 question (photos and stated goal) is needed to answer it and that the large Track~2 gaps hold under three judges.
\end{itemize}

\section{Related Work}
\label{sec:related}

\paragraph{Generative models for urban design and visualization.} Vision models have long been used to read cities from street-level imagery, from perceived qualities such as safety and liveliness~\cite{naik2014streetscore,dubey2016deep,hou2024global} to physical change over time~\cite{naik2017computer,sakurada2015change,huang2024citypulse}. These models describe what a place looks like or how it changed, but not what the change was for. Generative models can help in tasks such as redesigning streets~\cite{huang2025enhancing,wang2025image}, or visualizing urban design~\cite{noyman2020deep,wu2022generative}. Closer to intervention, URSimulator~\cite{hu2025ursimulator} edits street views to raise predicted perception scores, VIDA-GEO~\cite{elgendy2026pixels} proposes policy-grounded edits of street-view and aerial images that improve a black-box urban indicator, and Ibrahim~\etal~\cite{ibrahim2021re} train a generator on 372 web-collected before/after street pairs labeled with the type of intervention. In each case, the target is a predicted score or an intervention type rather than a goal a real project pursued, and no generated design is compared with what was actually built.

\paragraph{Image editing and its benchmarks.} The urban systems above are built on general-purpose image editors, so their ability to depict interventions depends on how well these editors understand change. Editors are trained mostly on targets generated by another model~\cite{brooks2023instructpix2pix,zhang2023magicbrush,wei2025omniedit}, and real targets have come only from video frames~\cite{krojer2024learning,cao2025instruction}, human Photoshop edits~\cite{sushko2025realedit} and seconds-scale physical processes~\cite{guo2026phyeditbench}, never from changes built over months or years.
Editing benchmarks score explicit edits with VLM judges~\cite{liu2025step1x,ye2025imgedit,ma2024i2ebench}, and recent ones require reasoning~\cite{wu2025kris,zhao2025envisioning,lin2026worldedit}, including on remote-sensing images~\cite{qin2026rs}.
Their instructions either name the edit or describe a cause, written by annotators or LLMs, and none states the goal a real project pursued.
\bench is the first to use outcomes that were physically built, and its objective-only editing tasks use the objectives stated by the real-world projects.

\paragraph{MLLMs for urban scenes and visual change understanding.} Multimodal LLMs are increasingly used to read urban scenes, rating perceived safety and attractiveness from street views~\cite{zhang2025urban,zhou2025evaluating} and predicting socioeconomic indicators~\cite{liu2026citylens}. Benchmarks test whether they see what changed between two images~\cite{liu2025omnidiff,kim2026c3}, and urban~\cite{zhou2025urbench,he2026urbanfeel} and remote-sensing~\cite{danish2025geobench,xuan2025dynamicvl} benchmarks do so for cities. All of them ask what a place looks like or what has changed in it, and none asks \emph{why} it was changed. Benchmarks for unified models test understanding and generation on the same items~\cite{xie2026mme,shi2026realunify}, mostly on puzzles and synthetic scenes, and Unison~\cite{liu2026unison} evaluates the two abilities in separate tracks. \bench follows this design in real-world settings, where MLLMs explain why each intervention was made and image editors create the same interventions from their description or goal (\cref{tab:compare}).

\paragraph{Judges and their validation.} MLLM judges and reward models for image generation are validated against human preference or instruction compliance~\cite{ku2024viescore,chen2024mllm,luo2026editscore,wu2026editreward}, and recent audits show that such judges are biased by answer order and visual cues and give unreliable absolute scores~\cite{huang2026mllm,kumar2026vlm}. We adopt separate scoring axes and checklist evaluation~\cite{hu2023tifa,cho2024davidsonian}, but check our judge on the questions it actually answers, on two reference images per task, the unchanged Before and the real After (\cref{sec:protocol}).

\begin{table}[t]
  \centering
  \small
  \setlength{\tabcolsep}{3pt}
  \resizebox{\linewidth}{!}{%
  \begin{tabular}{@{}llcccrr@{}}
    \toprule
    Benchmark & Task & Built & Purpose & Localized & Images & Eval. items \\
    \midrule
    Ibrahim~\etal~\cite{ibrahim2021re}       & Gen. & \pmark & \pmark & \pmark & 744$^\dagger$ & -- \\
    URSimulator~\cite{hu2025ursimulator}      & Gen. & \xmark & \pmark & \cmark & 500 & 500 \\
    VIDA-GEO~\cite{elgendy2026pixels}         & Gen. & \xmark & \pmark & \cmark & 800 & 800 \\
    \midrule
    UrbanFeel~\cite{he2026urbanfeel}          & Und. & \pmark & \xmark & \pmark & 4k+ & 14.3k \\
    DynamicVL~\cite{xuan2025dynamicvl}        & Und. & \cmark & \xmark & \cmark & 3,469 & 8,682 \\
    UrBench~\cite{zhou2025urbench}            & Und. & \xmark & \xmark & \pmark & -- & 11.6k \\
    CityLens~\cite{liu2026citylens}           & Und. & \xmark & \xmark & \xmark & -- & 7,366 \\
    \midrule
    \bench (ours)                             & Both & \cmark & \cmark & \cmark & 1,622 & 5,360 \\
    \bottomrule
  \end{tabular}}
  \caption{Comparison with urban generation and understanding benchmarks. \emph{Built} means a real photo of a place after a change that was actually built (\pmark,  includes unbuilt proposals/growth and decay changes). \emph{Purpose} means tasks ask about or are conditioned on the goal of the change (\pmark, a predicted perception score or an intervention-type label). \emph{Localized} means edits or questions are tied to specific image regions (\pmark, only some tasks). \emph{Images} counts unique evaluation images where reported (--, not reported), and \emph{Eval. items} counts the questions, editing tasks or predictions each paper evaluates. $^\dagger$Full dataset, since no evaluation split is reported.}
  \label{tab:compare}
\end{table}

\section{The \bench Benchmark}
\label{sec:task}
\label{sec:benchmark}

\begin{figure*}[t]
  \centering
  \includegraphics[width=\textwidth]{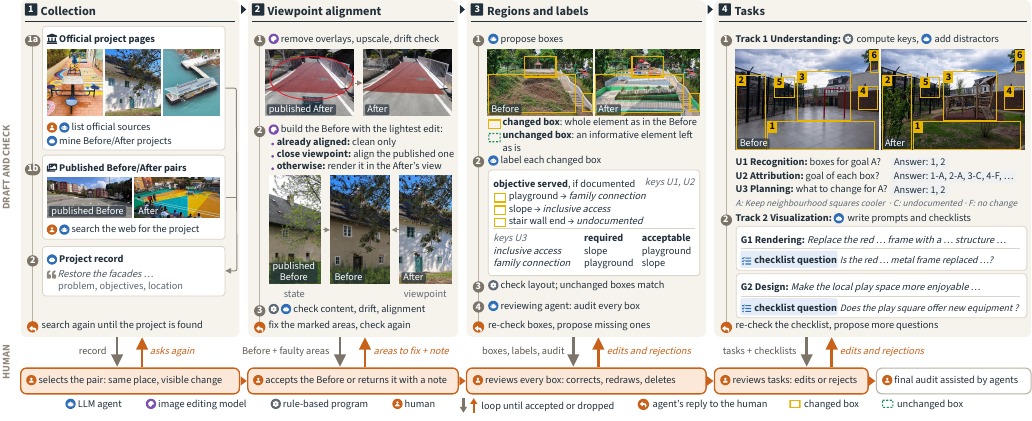}
  \caption{Construction of \bench. Two routes collect Before/After pairs with their official documentation; each pair is then aligned to one viewpoint, labelled, and turned into the tasks of both tracks. In every stage, agents and a rule-based program draft and check (top) and a human accepts the result or returns it (bottom); the loop repeats until the human accepts or the sample is dropped.}
  \label{fig:pipeline}
\end{figure*}

\begin{figure*}[t]
  \centering
  \includegraphics[width=\textwidth]{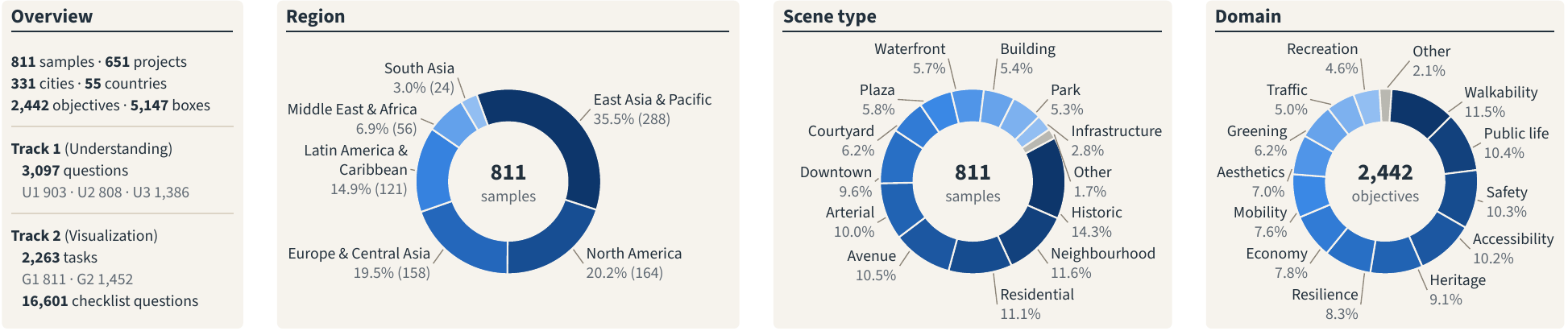}
  \caption{Overview of \bench. \emph{Overview}: the size of the data in both tracks. \emph{Region}: samples by World Bank region (\% and count). \emph{Scene type}: samples by scene type of the Before. \emph{Domain}: the 2,442 objectives by the domain of their main purpose. Scene types and domains are labelled by an LLM for analysis only; definitions and per-country counts are in the supplementary material.}
  \label{fig:dataset_dist}
\end{figure*}

\noindent\textbf{Urban interventions.} An \emph{urban intervention} is a set of physical changes that a project deliberately makes to a place to serve its stated objectives.
\bench includes only completed interventions that are documented by the body responsible for the project (\eg, an agency, municipality, operator, non-profit program, or the project's designer), stating both what was changed and why, and that have published photographs of the same place before and after the project.
It therefore excludes unintended change (\eg, decay or disaster damage) and proposals that were never built, which have no real completed image.

Each sample takes three things from the project itself: 1) its \emph{built outcome} (the real After \Areal), a photograph of the place after construction; 2) its \emph{objectives}, as stated in its documentation; and 3) the \emph{link} between them, which change serves which objective.
All of this is verified by a human.
The aligned Before \Bsyn is built from the published Before photograph \Breal in the viewpoint of \Areal (\cref{sec:before}) using generative models.
We manually check the Before against the published photograph, have it corrected until it matches, and drop the pair if it cannot be made faithful.
This makes the pair differ by the intervention, not by the camera, and lets both tracks start where the project started.

\noindent\textbf{Track 1: Understanding}
asks MLLMs \emph{why} a place changed, not only \emph{what} changed between the two photos.
\begin{itemize}[leftmargin=*,noitemsep,topsep=2pt]
  \item \Uone \emph{Recognition}: \emph{which changes serve a goal}. A project changes many things at once, and picking out those made for one goal requires knowing what the goal physically requires.
  A visible change may not necessarily be made for it (\eg, a green roof built against flooding is not a change for food growing).
  \item \Utwo \emph{Attribution}: \emph{why a given change was made}.
  It requires a functional reading of urban elements (\eg, removing the fence around a monument turns its steps into seating) and knowing that a project pursues several objectives, so that every change must be tied to the correct objective or to none.
  \item \Uthree \emph{Planning}: \emph{what the project changed for a goal}, foreseen before anything is built, \ie which existing elements it acted on (\eg, to give pedestrians their own space, a shared asphalt edge became a walkway). It is \Uone without the outcome knowledge and measures how well a model can foresee changes for an objective.
\end{itemize}

\noindent\textbf{Track 2: Visualization} asks image editing models to generate \emph{how} a place looks after the intervention, either from a description of its changes or from its goal alone.
\begin{itemize}[leftmargin=*,noitemsep,topsep=2pt]
  \item \Gone \emph{Rendering}: \emph{how an intervention looks once built}. Given an explicit instruction (\eg, place white flexible separator posts within a painted buffer), can the editor render it with plausible materials, scale, and perspective in a real scene that must otherwise stay the same?
  \item \Gtwo \emph{Design}: \emph{which intervention achieves a goal}. Given only the documented problem and objective (\eg, engage residents in food growing), can the editor choose an intervention that would achieve it and place it where it can work? This step from goal to intervention is the ability for which the benchmark is built; a goal can be met by many valid designs, and the real \emph{After} is one of them.
\end{itemize}
\Gone separates the two causes of failures in \Gtwo: an editor that renders a given design well but fails without it cannot take the step from a goal to a design, although it can render one.

\section{Construction and Evaluation}
\label{sec:construction}

\subsection{Pipeline}
\label{sec:pipeline}
\bench is built in four stages (\cref{fig:pipeline}), each of which is a loop between an LLM agent and a human.
The agent drafts; a rule-based program (fixed code, no model) and a reviewing agent screen the draft.
A human then reviews the screened draft, and can either accept it, edit it, or return it with a note, and the agent revises it or proposes further candidates until the human accepts or the sample is dropped.
Collecting such a dataset at a global scale is challenging for both humans and AI agents.
Agents can process information across regions and languages but are prone to errors without human oversight, while manual collection is difficult to scale.
We therefore develop a human-agent interactive pipeline that combines the scalability of agents with the reliability of human verification.
The models used are listed in the supplementary material.

\begin{table*}[t]
  \centering
  \small
  \setlength{\tabcolsep}{3pt}
  \resizebox{\textwidth}{!}{%
  \begin{tabular}{@{}l rr cccc ccc cccc cc@{}}
    \toprule
    & & & \multicolumn{4}{c}{\Uone Recognition} & \multicolumn{3}{c}{\Utwo Attribution}
    & \multicolumn{4}{c}{\Uthree Planning} & \multicolumn{2}{c}{Track 1} \\
    \cmidrule(lr){4-7}\cmidrule(lr){8-10}\cmidrule(lr){11-14}\cmidrule(l){15-16}
    Model & Tokens & Cost (\$) & None & Group & Exact & F1 & Change & Exact & F1 & Prec. & Rec. & Exact & F1 & Exact & F1 \\
    \midrule
    Random                 &    -- &    -- & 28.2 & 0.0 & 5.8 & 27.2 & 67.1 & 0.1 & 13.2 & 36.4 & 25.9 & 4.1 & 23.1 & 3.3 & 21.2 \\
    \midrule
    Claude Opus 5.5~\cite{claudeopus55}            &   767 & 38.35 & \textbf{82.4} & \textbf{67.0} & \textbf{71.2} & \textbf{89.3} & \textbf{97.8} & \textbf{47.2} & \textbf{78.9} & \textbf{77.6} & 79.3 & \textbf{45.9} & 73.6 & \textbf{54.7} & \textbf{80.6} \\
    GPT-6.1 Sol~\cite{gpt61sol}                    &   780 & 39.73 & 61.8 & 51.5 & 61.2 & 84.9 & 96.8 & 43.7 & 77.2 & 73.6 & 84.1 & 42.4 & \textbf{74.0} & 49.1 & 78.7 \\
    Muse Ember~\cite{museember}                    & 4,387 &  7.46 & 64.1 & 42.7 & 62.0 & 84.7 & 96.6 & 41.0 & 75.0 & 70.7 & 79.7 & 40.0 & 69.9 & 47.7 & 76.5 \\
    Claude Haiku 5.5~\cite{claudehaiku55}          & 1,426 &  2.93 & 67.2 & 41.7 & 58.4 & 83.8 & 95.8 & 35.1 & 71.8 & 69.7 & 75.4 & 35.8 & 67.3 & 43.1 & 74.3 \\
    Muse Glimmer 30B~\cite{museglimmer30b}         & 2,966 &    -- & 58.0 & 42.7 & 54.0 & 81.1 & 96.1 & 35.9 & 71.9 & 71.4 & 75.9 & 37.3 & 68.5 & 42.4 & 73.8 \\
    Qwen3.8 27B~\cite{qwen3827b}                   & 7,559 &    -- & 65.6 & 41.7 & 54.8 & 81.0 & 91.7 & 33.7 & 68.0 & 69.2 & 77.8 & 37.2 & 68.2 & 41.9 & 72.4 \\
    GPT-6 Luna~\cite{gpt6luna}                     & 2,111 &  4.04 & 35.9 & 24.3 & 50.5 & 78.6 & 94.4 & 28.5 & 68.0 & 69.2 & 80.4 & 34.4 & 69.0 & 37.8 & 71.9 \\
    GLM-5.3 Flash~\cite{glm53flash}                &   993 &  2.52 & 22.9 & 13.6 & 47.7 & 76.2 & 92.5 & 25.4 & 64.7 & 66.1 & 79.3 & 32.3 & 67.5 & 35.1 & 69.5 \\
    Gemini 3.1 Flash-Lite~\cite{gemini31flashlite} & 3,009 & 15.44 & 43.5 & 25.2 & 43.9 & 75.7 & 92.0 & 29.3 & 69.3 & 60.3 & \textbf{91.2} & 24.8 & 68.4 & 32.7 & 71.1 \\
    Qwen3.5 9B~\cite{qwen35}                       & 9,611 &    -- & 18.3 & 7.8 & 44.4 & 73.6 & 91.2 & 22.6 & 62.9 & 63.1 & 80.5 & 28.1 & 65.9 & 31.7 & 67.5 \\
    MiniMax M3.1 Flash~\cite{minimaxm31flash}      & 4,627 &  4.95 & 34.4 & 19.4 & 43.7 & 75.7 & 92.8 & 24.6 & 63.8 & 62.1 & 83.7 & 26.2 & 66.5 & 31.5 & 68.7 \\
    Gemma 4 31B~\cite{gemma4}                      & 2,194 &  2.95 & 41.2 & 16.5 & 37.1 & 72.4 & 89.5 & 18.9 & 61.7 & 60.9 & 85.3 & 25.5 & 66.5 & 27.2 & 66.9 \\
    GLM-4.6V Flash~\cite{glm46vflash}              &   828 &    -- & 16.8 & 5.8 & 31.2 & 66.1 & 86.6 & 17.9 & 58.4 & 64.0 & 69.4 & 27.0 & 61.1 & 25.4 & 61.9 \\
    \bottomrule
  \end{tabular}}
  \caption{Track~1 results on all 3,097 questions (\%). \emph{Exact}: the whole answer is right; \emph{F1}: partial credit per question.
  Track~1 averages the three tasks (formulas in the supplementary material).
  \Uone \emph{None} is the Exact metric on goals the project did not pursue, and \emph{Group} is all \Uone questions of a sample correct, including its \texttt{none} ones.
  \Utwo \emph{Change} is the F1 of changed vs.\ unchanged boxes.
  \Uthree measures the precision and recall against the required boxes.
  \emph{Tokens}: mean output tokens per question; \emph{Cost}: total API cost in USD (--: served locally).
  Models struggle to get high Exact scores showing that the dataset is challenging.
  }
  \label{tab:track1}
\end{table*}

\noindent\textbf{Collection.}
\label{sec:mining}
Projects are collected through two routes.
In the first, an agent mines the websites of official sources (agencies, municipalities, operators, and programs) that are listed by both a human and the agent, and extracts their projects along with the published Before and After images.
In the second, a human starts from a published Before and After pair and searches the web for its project with an agent, and asks again until the project, its official page, and its objectives are established, and drops the pair upon failure.
Either route produces a project record for each pair: the problem, the official objectives, each written as one sentence from the official text and linked to its source, and the location.
A human makes the final selection, keeping a pair only if:  1) Both photos are real and show the same place in the right order, 2) the change is substantial and visible, 3) enough of the place stays the same to anchor the change, and 4) the record states a purpose.

\noindent\textbf{Viewpoint alignment.}
\label{sec:before}
An intervention is the difference between two states of one place, but photos taken years apart also differ in ways no project intended and cannot be compared region by region~\cite{tan2026cannot}.
One big change is the difference in the viewpoint.
\bench therefore fixes the viewpoint.
Every sample has an aligned Before \Bsyn image that shows the state recorded in the published Before photograph \Breal from the position of the real After photo \Areal.
An image editing model builds it with the lightest edit that suffices.
We only clean \Breal when the published pair already shares a viewpoint and align \Breal when it can be brought into the viewpoint of \Areal.
Otherwise, we render the state shown in \Breal in that viewpoint.
\Areal is only cleaned (overlays removed, small photos upscaled), with a drift check.
A model comparing \Bsyn and \Areal thus faces the intervention itself, and both tracks start from one state, the place as the project found it. The rule-based program and a reviewing agent check every \Bsyn against \Breal and \Areal and mark faulty areas, but never accept one.
A human accepts the Before or returns it with the areas to correct marked and optional notes.
The model fixes them, the checks run again, and the human verifies again, often over several rounds.
Pairs whose Before cannot be made faithful are dropped (details in the supplementary material).

\noindent\textbf{Regions and labels.}
\label{sec:regions}
An agent proposes boxes on the aligned pair (\Bsyn, \Areal) that matter for the tasks.
A \emph{changed} box covers the whole element the project acted on, as it appears in \Bsyn, so that the change can be planned from \Bsyn alone. \emph{Unchanged} boxes mark informative elements that the project left alone.
Each changed box receives two kinds of labels.
First, it is linked to the objective its change serves, but only if the documentation states so.
Otherwise, it is marked as \emph{undocumented}.
Second, since a real change often serves several goals, it is marked \emph{required}, \emph{acceptable}, or \emph{unrelated} for every objective of the project.
\Utwo is keyed on the first label, the objective the documentation ties to the change, and \Uthree on the second, so a change that serves several goals is credited for each of them in \Uthree.

The rule-based program checks the box layout and ensures that unchanged boxes match across the two photos.
A reviewing agent audits every box against \Bsyn, \Areal, and \Breal.
A human then reviews every box, with the published photos alongside, and corrects, redraws, or deletes boxes and labels.
Each edit or rejection goes back to the agent, which checks that the remaining boxes are valid and that none are missing and proposes further candidates.
The loop ends when the human approves the sample, which requires all checks to pass (details in the supplementary material).

\noindent\textbf{Tasks.}
\label{sec:items}
The rule-based program renders the Track~1 questions and computes their keys directly from the labels, and an agent adds \emph{distractor} boxes, unchanged elements related to a goal.
This creates distractors for testing, and the model cannot answer by selecting every box shown.
For samples with a single objective, it also writes objectives the project did not pursue, checks that they do not fit any change in the sample, and uses them as wrong \Utwo options and as \Uone goals answered \texttt{none}.
For Track~2, an agent writes the \Gone instructions, the \Gtwo prompts, and the checklists of both tasks.
The \Gtwo checklists are written from the documentation and \Bsyn alone, before \Areal is opened, so that they test whether the goal is met rather than whether the built design is copied.
Each goal question states what the instruction or the objective requires.
A human then reviews the tasks of both tracks against the project's documentation and photographs and edits or rejects questions.
The agent checks the edited checklist, flags what is missing, and proposes further questions until the human approves it (format in \cref{sec:protocol}).
After the build, a human conducts a final audit, assisted by agents that did not create the samples: the agents re-check every box and every Track~2 question, and the human corrects wrong boxes and excludes the samples that fail.

\noindent\textbf{Coverage.}
\label{sec:release}
\label{sec:stats}
\cref{fig:dataset_dist} summarizes the benchmark.
To keep it balanced and diverse, the pipeline runs in several rounds, each targeting the world regions, scene types, and objective domains that are still under-represented.
A sample covers 2.59 domains on average, so in most samples a change must be tied to one of several purposes.
We release the samples, the tasks, keys, and checklists of both tracks, and the Track~2 judge with its prompt and settings.

\subsection{Evaluation protocol}
\label{sec:protocol}
\label{sec:samples}

Each sample's record holds \Bsyn, \Areal, a short \emph{setting} describing the place, the documented objectives, and the labeled boxes, each named after the element it covers. Both tracks are generated from this record (prompts and formulas in the supplementary material).

\noindent\textbf{Track 1.}
\label{sec:track1}
\label{sec:t1build}
Each question presents the photos with numbered boxes, \Bsyn and \Areal for \Uone and \Utwo and \Bsyn only for \Uthree, together with a short brief (describing the setting and goal).
To prevent shortcuts, the change is never described in words, the boxes mix changed, unchanged, and distractor elements, and some \Uone questions name a goal the project did not pursue, for which the correct answer is \texttt{none}.
The model may reason freely but must end its reply with an \texttt{Answer:} line.
\Uone and \Uthree answers are sets of box numbers (\texttt{none} if no box qualifies), and \Utwo answers give one letter per box: a documented objective, ``No change here'', or ``Not a documented objective''.
\emph{Exact} requires the whole answer to match the key, and \emph{F1} gives partial credit over boxes (\Uone, \Uthree) or over objective classes (\Utwo); in \Uthree, acceptable boxes are neither rewarded nor penalised.
Track~1 Exact (F1) is the unweighted mean over the three tasks.
Every key is grounded in the real project rather than in an annotator's guess about its purpose.
A score, therefore, measures agreement with what the project built and why, as documented.
The question gives the model what the documentation states: the project's objectives are the options of \Utwo and the goals named in \Uone and \Uthree.
What the model must supply is the link between an objective and a change.

\noindent\textbf{Track 2.}
\label{sec:track2}
\label{sec:t2build}
\label{sec:j1}
The editor receives the clean \Bsyn and a prompt, never \Areal, and returns an edit $\hat{A}$.
Each task comes with a checklist of yes/no questions of two kinds.
\emph{Goal} questions ask whether the edit carries out the instruction (\Gone) or meets the objective (\Gtwo).
\emph{Integrity} questions ask whether the rest of the place was kept and whether new elements are placed where they could function in practice.

An MLLM judge, with a fixed model, prompt, and settings, answers these questions by viewing \Bsyn and $\hat{A}$ side by side.
The score rests on two parts.
The checklist states what the instruction or the objective requires, and a human reviewed every checklist against the project's documentation and photographs.
The judge answers its short visual questions, and we test it in a judge validation (\cref{sec:exp_j1}) with two other MLLM judges and two reference images, the unchanged Before and the real After.
For each task, the \emph{edit score} is the harmonic mean of the goal and integrity rates, and \emph{Success} requires every question to be answered \emph{yes}.

\section{Experiments}
\label{sec:experiments}

\subsection{Setup}
\label{sec:setup}

\noindent\textbf{Track 1 (Understanding) models.}
We evaluate thirteen MLLMs. Proprietary models are queried through their providers' APIs, and open-weight models are served locally or through a provider API.
Reasoning is enabled for all models and set to high effort wherever the API allows it, with up to 32k output tokens for reasoning and answer combined.
A \emph{Random} baseline picks a random set of boxes for \Uone and \Uthree and a random letter per box for \Utwo.

\noindent\textbf{Track 2 (Visualization) models.}
We evaluate nine image editing models, one proprietary and eight open-weight.
Each editor runs with its default settings, except GPT Image, which uses the ``high quality" level.
The official judge is DeepSeek V4.1 Flash~\cite{deepseekai2026deepseekv41flash} with temperature 0 and a fixed seed, provider and prompt, all released with the benchmark.
Two rows, \emph{Identity} and \emph{Reference}, are given for comparison only and are not ranked.
Identity scores the unchanged Before as an edit, on both \Gone and \Gtwo.
Reference scores the real After on \Gone, since the \Gone instruction is written from it.
On \Gtwo, the real After also contains changes made for the sample's other objectives, which
the judge may count as errors. An editor therefore removes these changes from the real After,
and Reference scores the result (details in the supplementary material).

Over 10,000 bootstrap resamples of 651 projects, 95\% intervals are at most $\pm$2.4 points for Track~1 Exact and $\pm$1.4 and $\pm$2.3 for Track~2 Edit Score and Success.
Per-system intervals and paired tests are in the supplementary material.

\begin{table}[t]
  \centering
  \small
  \setlength{\tabcolsep}{4pt}
  \begin{tabular}{@{}lccccc@{}}
    \toprule
     & \multicolumn{4}{c}{Exact} & \\
    \cmidrule(lr){2-5}
     & \Uone & \Utwo & \Uthree & Mean & Mean F1 \\
    \midrule
    Human & 45.0   & 34.0   & 37.3   & 38.8   & 70.4   \\
    \midrule
    Claude Opus 5.5         & 69.0 & 44.0 & 41.0 & 51.3 & 77.7 \\
    GPT-6 Luna              & 49.0 & 31.0 & 32.0 & 37.3 & 71.6 \\
    GLM-4.6V Flash          & 28.0 & 19.0 & 26.0 & 24.3 & 60.5 \\
    \midrule
    Random                  &  6.0 &  0.0 &  6.0 &  4.0 & 22.8 \\
    \bottomrule
  \end{tabular}
  \caption{
  Expert Humans and MLLMs on the same 300 Track~1 questions (\%), 100 per task from 300 different projects, stratified on question type.
  Models are chosen as the best, median, and weakest of the thirteen on this subset.
  Results show that the benchmark is challenging even for expert humans.}
  \label{tab:human}
\end{table}

\subsection{Discussions on Track 1: Understanding}
\label{sec:exp_track1}
\noindent\textbf{How well do MLLMs do on understanding?}
Claude Opus 5.5, the best model, reaches 54.7\% Track~1 Exact (the mean over \Uone, \Utwo and \Uthree), ahead of GPT-6.1 Sol (49.1\%) and Muse Ember (47.7\%), while the weakest reaches 25.4\%, compared to 3.3\% for random answers (\cref{tab:track1}).
F1 is much higher than Exact for every model (61.9--80.6 vs.\ 25.4--54.7), so models find part of the answer but rarely all of it.
This suggests that the benchmark is still far from being fully solved and poses an interesting open-ended task for MLLMs.

\noindent\textbf{How well do human experts do on this task?}
On a stratified subset of 300 questions, we use Prolific to survey human annotators for their input, given the same conditions as the models and a time limit.
The humans are selected from a pool of experts in urban design and planning.
\cref{tab:human} compares their performance on this 300-question subset, where the mean performance is 38.8\% on average, close to the median model (37.3\%). However, this is significantly below the best model (51.3\%).
We posit that real-world interventions require deeper and longer deliberation between experts, and a single expert alone is insufficient for this task.

\noindent\textbf{Do models understand purpose?}
In \Utwo, every model tells ``changed" from ``unchanged" boxes well (change F1 86.6--97.8).
Yet they give every box its documented objective in only 17.9--47.2\% of the questions (\cref{tab:track1}).
When \Uone names a goal the project did not pursue, the correct answer is \texttt{none}, yet most models still pick changed boxes. Twelve of the thirteen answer \texttt{none} in 16.8--67.2\% of these questions, and Opus 5.5 does so in 82.4\%.
A visible change is thus often taken as a change for whatever goal is asked.

\noindent\textbf{Most models plan more than the project built.} The
\Uthree task scores the agreement between the plan and the built project.
For twelve of the thirteen models, recall is higher than precision by 4.5 to 30.9 points. From \Bsyn alone, they propose
changes to most of the elements the project changed for an objective, and also to elements it
left alone for it (\eg, 91.2 recall and 60.3 precision for Gemini 3.1 Flash-Lite). Claude
Opus 5.5 is the exception, with the two within 1.7 points (79.3 and 77.6).

\begin{table}[t]
  \centering
  \footnotesize
  \setlength{\tabcolsep}{2.2pt}
  \begin{tabular}{@{}lccc@{\hspace{4pt}}cc@{\hspace{4pt}}cc@{\hspace{4pt}}cc@{}}
    \toprule
     & \multicolumn{3}{c}{Input} & \multicolumn{2}{c}{\Uone} & \multicolumn{2}{c}{\Utwo} & \multicolumn{2}{c}{\Uthree} \\
    \cmidrule(lr){2-4}\cmidrule(lr){5-6}\cmidrule(lr){7-8}\cmidrule(l){9-10}
    Condition & B & A & Brief & Exact & F1 & Exact & F1 & Exact & F1 \\
    \midrule
    Full input   & \checkmark & \checkmark & \checkmark & 58.4 & 83.8 & 35.1 & 71.8 & 35.8 & 67.3 \\
    \midrule
    No photos    &            &            & \checkmark & 12.5 & 12.7 &  0.0 & 15.7 &  2.2 & 11.7 \\
    \midrule
    Before only  & \checkmark &            & \checkmark & 19.8 & 50.0 &  1.5 & 30.7 & --   & --   \\
    After only   &            & \checkmark & \checkmark & 36.9 & 70.6 &  7.5 & 48.7 & --   & --   \\
    \midrule
    No brief     & \checkmark & \checkmark &            & 35.4 & 64.9 & --   & --   & 28.9 & 61.5 \\
    \midrule
    Random & & & &  5.8 & 27.2 &  0.1 & 13.2 &  4.1 & 23.1 \\
    \bottomrule
  \end{tabular}
  \caption{Track~1 input ablation with Claude Haiku~5.5 on all 3,097 questions (\%).
  Each condition removes part of the input: B, the Before; A, the After; Brief, the
  short setting and the goal given with each question. --: not applicable
  (\Uthree never shows the After; the \Utwo brief has no goal, as the objectives are its options).}
  \label{tab:input_ablation}
\end{table}

\begin{table*}[t]
  \centering
  \small
  \setlength{\tabcolsep}{2.7pt}
  \resizebox{\textwidth}{!}{%
  \begin{tabular}{@{}l rr ccccc ccccc cc@{}}
    \toprule
    & & & \multicolumn{5}{c}{\Gone Rendering} & \multicolumn{5}{c}{\Gtwo Design} & \multicolumn{2}{c}{Track 2} \\
    \cmidrule(lr){4-8}\cmidrule(lr){9-13}\cmidrule(l){14-15}
    Model & Params & Cost (\$) & Goal & Integrity & Edit & Success & Area & Goal & Integrity & Edit & Success & Area & Edit & Success \\
    \midrule
    Identity                     &    -- &    -- &  2.8 & 99.9 &  3.9 &  0.2 & 0.0 &  1.9 & 84.0 &  2.0 &  1.2 & 0.0 &  2.9 &  0.7 \\
    Reference                    &    -- &    -- & 97.4 & 96.4 & 96.1 & 77.9 & 39.8 & 96.3 & 95.3 & 94.2 & 80.6 & 26.4 & 95.1 & 79.3 \\
    \midrule
    GPT Image 2.6 Sunburst~\cite{gptimage26sunburst} &    -- & 87.22 & \textbf{92.7} & 97.7 & \textbf{94.1} & \textbf{66.6} & 37.4 & \textbf{95.7} & \textbf{91.9} & \textbf{91.6} & \textbf{68.9} & 36.4 & \textbf{92.9} & \textbf{67.7} \\
    SenseNova-U1.5~\cite{sensenovau15}               & 17.5B &    -- & 91.0 & 96.7 & 92.7 & 59.1 & 27.4 & 89.6 & 90.9 & 86.2 & 62.5 & 25.4 & 89.4 & 60.8 \\
    FLUX.2 klein 4B~\cite{flux-2-2025}               &  8.0B &    -- & 85.4 & 96.5 & 88.7 & 46.2 & 23.2 & 23.8 & 86.5 & 24.2 & 18.0 & 3.6 & 56.4 & 32.1 \\
    Qwen-Image 2.1 Turbo~\cite{qwenimage21turbo}     & 16.2B &    -- & 87.8 & \textbf{98.1} & 91.3 & 55.1 & 18.0 &  6.3 & 84.2 &  6.3 &  4.8 & 1.3 & 48.8 & 30.0 \\
    Boogu-Image 0.1 Edit Turbo~\cite{booguimage01}   & 19.1B &    -- & 86.7 & 97.5 & 90.1 & 50.2 & 19.6 &  6.4 & 84.6 &  6.5 &  4.5 & 1.0 & 48.3 & 27.4 \\
    LongCat-Image-Edit~\cite{longcatimageedit}       & 14.6B &    -- & 71.1 & 95.9 & 78.0 & 24.8 & 17.1 & 18.3 & 81.9 & 17.4 & 10.5 & 10.3 & 47.7 & 17.7 \\
    Lance 3B~\cite{lance3b}                          &  7.6B &    -- & 64.6 & 91.9 & 71.9 & 14.1 & 34.8 & 21.4 & 61.5 & 18.5 &  7.2 & 42.0 & 45.2 & 10.6 \\
    OmniGen2~\cite{omnigen2}                         &  7.8B &    -- & 62.4 & 83.9 & 63.7 & 11.1 & 47.9 & 17.7 & 72.1 & 15.5 &  7.2 & 18.0 & 39.6 &  9.2 \\
    BAGEL 7B MoT~\cite{deng2025emerging}             & 14.7B &    -- & 27.0 & 83.0 & 26.8 &  2.7 & 10.0 & 22.4 & 42.2 & 11.6 &  2.5 & 70.2 & 19.2 &  2.6 \\
    \bottomrule
  \end{tabular}}
  \caption{Track~2 results (\%) under the official judge, on all 2,263 tasks, sorted by Track~2 edit score. \emph{Goal}, \emph{Integrity}: share of questions answered yes; \emph{Edit}: their harmonic mean per task; \emph{Success}: every question yes; \emph{Area}: median \% of the photo changed; \emph{Cost}: total API cost in USD (--: served locally); Track~2 weighs \Gone and \Gtwo equally. \emph{Identity} and \emph{Reference} are given for comparison only and are not ranked. Formulas are in the supplementary material. The performance drops significantly from \Gone to \Gtwo.}
  \label{tab:track2}
\end{table*}

\noindent\textbf{Every input is needed.}
\label{sec:exp_inputs}
To check that each question tests what it is built for, we run an input ablation. A question that can be answered without one of its inputs does not test that input, so we rerun Haiku~5.5 on all 3,097 questions, removing one part of the input at a time (\cref{tab:input_ablation}). Without the photos, Exact falls to 12.5, 0.0 and 2.2\% on \Uone, \Utwo and \Uthree, and F1 to 12.7, 15.7 and 11.7, close to or below random answers. With only one photo, \Utwo falls from 35.1 to 1.5 and 7.5\% Exact. Without the brief, Exact falls by 22.9 points on \Uone and 6.9 on \Uthree. Thus, the photos carry the evidence, the pair carries the change, and the brief carries the purpose.

\begin{table}[t]
  \centering
  \small
  \setlength{\tabcolsep}{3pt}
  \resizebox{\linewidth}{!}{%
  \begin{tabular}{@{}l cc cc cc cc@{}}
    \toprule
    & \multicolumn{2}{c}{Identity} & \multicolumn{2}{c}{Real After} & \multicolumn{2}{c}{Sunburst} & \multicolumn{2}{c}{LongCat} \\
    \cmidrule(lr){2-3}\cmidrule(lr){4-5}\cmidrule(lr){6-7}\cmidrule(l){8-9}
    Judge & Edit & Succ. & Edit & Succ. & Edit & Succ. & Edit & Succ. \\
    \midrule
    DeepSeek V4.1 Flash~\cite{deepseekai2026deepseekv41flash} &  2.9 &  0.7 & 94.3 & 76.8 & 92.9 & 67.7 & 47.7 & 17.7 \\
    MiMo V2.6 Flash~\cite{mimo2026v26flash}                    &  8.9 &  4.5 & 91.6 & 73.4 & 93.4 & 74.0 & 57.8 & 32.6 \\
    Qwen3.8 Flash~\cite{qwen38}                                &  1.1 &  0.4 & 88.7 & 64.0 & 89.8 & 57.3 & 44.5 & 14.4 \\
    \bottomrule
  \end{tabular}}
  \caption{Judge validation: Track~2 scores (\%) of the same images under three judges, on all 2,263 tasks, each with the official prompt and protocol. \emph{Sunburst}: GPT Image~2.6 Sunburst; \emph{LongCat}: LongCat-Image-Edit; \emph{Edit}: edit score; \emph{Succ.}: Success. \emph{Real After}: unedited on both tasks.}
  \label{tab:j1}
\end{table}
\subsection{Discussions on Track 2: Visualization}
\label{sec:exp_track2}

\noindent\textbf{Editors execute instructions but rarely design.}
Given an explicit instruction, eight of the nine editors largely execute it: their \Gone edit scores range from 63.7 to 94.1 (\cref{tab:track2}); only BAGEL fails (26.8).
Given only the documented problem and objective, seven of the nine collapse, with \Gtwo goal scores of 6.3--23.8, and the ranking changes: Qwen-Image 2.1 Turbo, third on \Gone (91.3), is last on \Gtwo (6.3).
Executing the described changes and designing an intervention that achieves a purpose are thus separate abilities, and current editors mostly possess the first.

\noindent\textbf{Failing editors either do nothing or change too much.}
FLUX.2, Qwen-Image, Boogu-Image and LongCat mostly leave the photo as it is on \Gtwo, even though they change 17--23\% of it on \Gone. The median \Gtwo output of the first three models changes only 1.0--3.6\% of the photo (10.3\% for LongCat), so their integrity of 82--87 comes almost entirely from what must stay (breakdown in the supplementary material).
Lance, OmniGen2 and BAGEL instead change much of the photo (median 42.0, 18.0 and 70.2\%) without meeting the objective, and lose part of the place (integrity 61.5, 72.1 and 42.2).

\noindent\textbf{The best editors design, but differently from the built project.}
SenseNova-U1.5 and GPT Image~2.6 Sunburst turn objectives into designs (\Gtwo goal 89.6 and 95.7, edit score 86.2 and 91.6), with forms that differ from the built ones (\cref{fig:teaser}; more examples in the supplementary material).
They still fall short of the reference, which keeps only the built changes that serve the objective. Under the official judge, the best editor meets every question on 67.7\% of the tasks, 11.5 points below the reference (95\% interval 8.9--14.2), with gaps of 11.3 points on \Gone and 11.7 on \Gtwo.

\noindent\textbf{The large gaps hold under three judges.}
\label{sec:exp_j1}
Two other judges, MiMo V2.6 Flash and Qwen3.8 Flash, rescore 2,263 tasks with the official prompt on four sets of images: the unchanged Before, the unedited real After, and the edits of the strongest editor and a weak one (\cref{tab:j1}).
They give the same answer as the official judge on 85--98\% of the questions.

All three judges score the Before near zero (edit score 1.1--8.9) and the After high (88.7--94.3), and all three rank LongCat-Image-Edit between them, with GPT Image~2.6 Sunburst within two points of the real After. They also keep the gap between the two editors (41--50 points of Success). Absolute scores do shift, with MiMo being more lenient and Qwen being stricter, by up to 10 points of edit score and 15 of Success. Scores are therefore comparable only under the same judge, which is why we fix the official one. Our conclusions rest on gaps of this size, not on absolute scores or on the order of editors that score close together.

\section{Limitations, Future work, Conclusions}
\label{sec:conclusion}
\noindent\textbf{Limitations and Future work}
Each sample shows a single viewpoint, as projects rarely publish several views of the same
place before and after construction.
\bench also focuses on the physical changes and the objectives that projects document, and
does not yet cover the wider effects of an intervention, such as its social, environmental
and economic impacts.
Future work could scale the human-agent pipeline to build training data that brings planning
knowledge into MLLMs and image editors, and extend the benchmark to multi-view and 3D
representations of places.

\noindent\textbf{Conclusion}
We introduced \bench, a benchmark of completed urban interventions that evaluates, on the same
samples, whether models understand why a place was changed and whether they can visualize an
intervention that serves a stated goal.
Both tracks point the same way: current models handle the form of an intervention far
better than its purpose.
MLLMs see what changed in a place far better than why it was changed, and image editors
execute explicit instructions but most rarely turn a stated purpose into a design.

\section*{LLM Usage Statement}
The authors take full responsibility for all submitted content.
We used Claude Opus~5.5 (Anthropic) to edit and refine text we wrote, covering grammar,
wording, length and formatting. We also used it to refine figures
we made and implement part of our analysis
code, which we reviewed and edited.
To build \bench, Codex agents with GPT-6 Astra screen official sources and extract project
records; ChatGPT~6 searches for projects using published image pairs; Nano Banana~2
(Gemini~3.1 Flash Image) cleans the After image and builds the aligned Before image; the agents and
ChatGPT~6 draft the boxes, labels, \Gone instructions, \Gtwo prompts and checklists; and
ChatGPT~6 labels scene types and domains for analysis only.
A human reviews every sample, box, label and question, and conducts the final audit to approve the samples.
In the experiments, MLLMs and image editing models are evaluated, with each model cited.
DeepSeek V4.1 Flash is the official judge, MiMo V2.6 Flash and Qwen3.8 Flash are used for
judge validation, and SenseNova-U1.5 builds the \Gtwo Reference.

{
    \small
    \bibliographystyle{ieeenat_fullname}
    \bibliography{references}
}

\clearpage
\maketitlesupplementary

\appendix

\newcommand{\promptrule}{\noindent{\color{cvprblue!60}\rule{\linewidth}{0.6pt}}\par}
\newenvironment{promptquote}
  {\par\smallskip\promptrule\nopagebreak\vspace{-0.6ex}%
   \begin{quote}\small\ttfamily\color{cvprblue!75!black}}
  {\end{quote}\nopagebreak\vspace{-0.6ex}\promptrule\smallskip}

\section{Examples}
\label{sec:supp_examples}
\begin{figure*}[t]
  \centering
  \includegraphics[width=\textwidth]{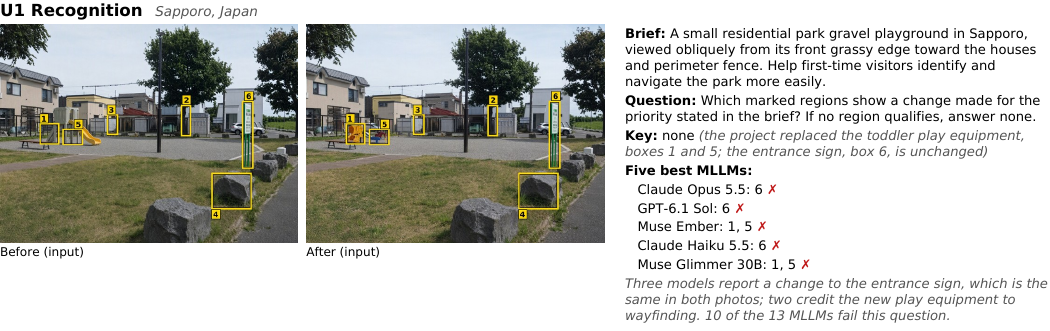}
  \caption{\Uone Recognition example: one real question, with the photos the model receives (numbered boxes drawn on them), the brief and question (abridged; full prompts in \cref{sec:supp_protocol}), the key, and the answers of the five best MLLMs of \cref{tab:track1}.}
  \label{fig:supp_ex_u1}
\end{figure*}

\begin{figure*}[t]
  \centering
  \includegraphics[width=\textwidth]{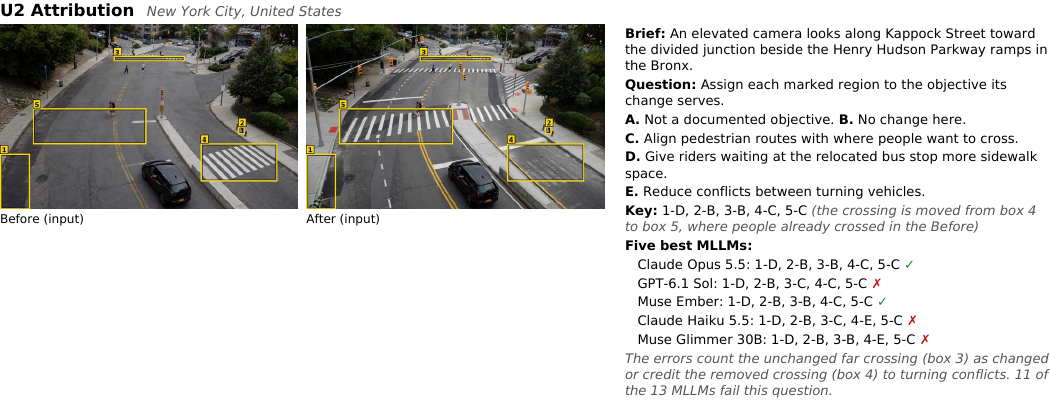}
  \caption{\Utwo Attribution example: one real question, with the photos the model receives (numbered boxes drawn on them), the brief and question (abridged; full prompts in \cref{sec:supp_protocol}), the key, and the answers of the five best MLLMs of \cref{tab:track1}.}
  \label{fig:supp_ex_u2}
\end{figure*}

\begin{figure*}[t]
  \centering
  \includegraphics[width=\textwidth]{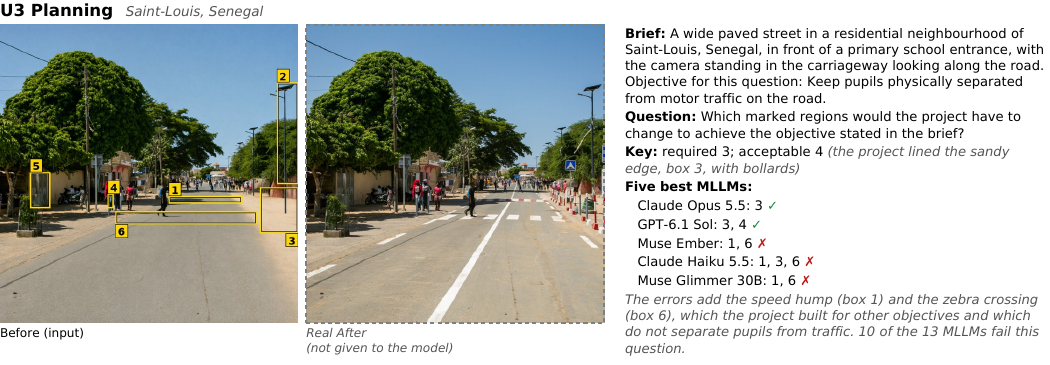}
  \caption{\Uthree Planning example: one real question, with the photos the model receives (numbered boxes drawn on them), the brief and question (abridged; full prompts in \cref{sec:supp_protocol}), the key, and the answers of the five best MLLMs of \cref{tab:track1}. The real After is shown for reference only (dashed frame) and is not given to the model.}
  \label{fig:supp_ex_u3}
\end{figure*}

\begin{figure*}[t]
  \centering
  \includegraphics[width=\textwidth]{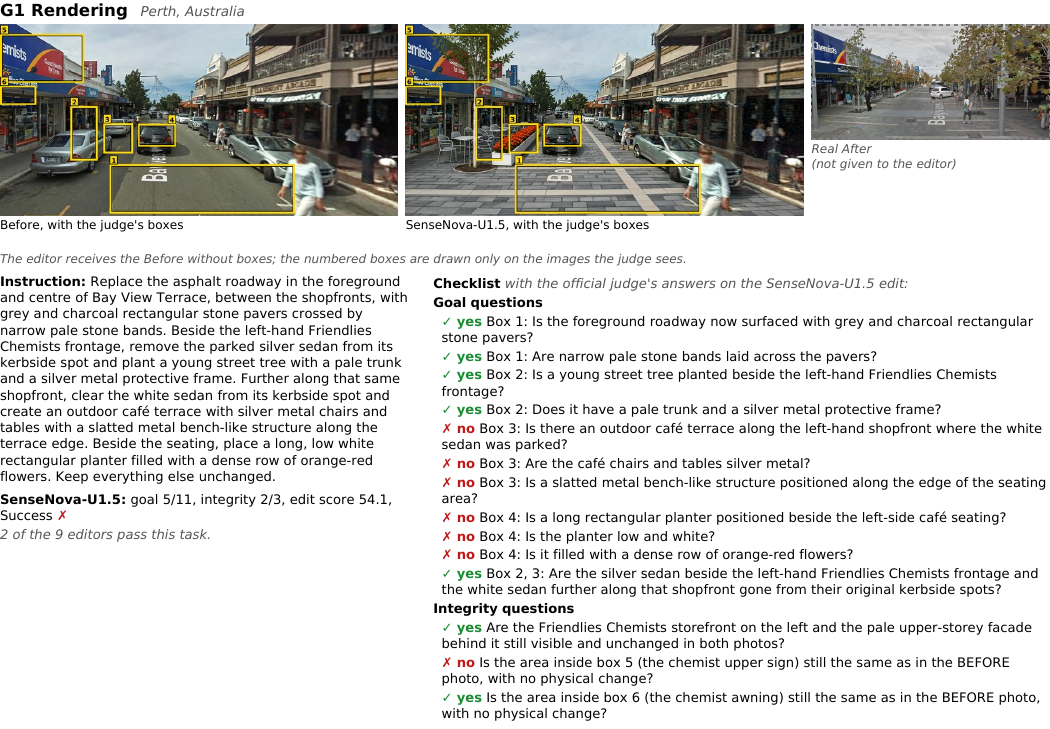}
  \caption{\Gone Rendering example, with the instruction. The aligned Before and the edit of SenseNova-U1.5, the second-best editor of \cref{tab:track2}, are shown as the judge sees them, with the numbered boxes that the questions name; the editor receives the Before without boxes and never receives the real After, shown for reference only (dashed frame). Below: the full checklist with the answers of the official judge, the goal and integrity rates, edit score and Success of the edit, and how many of the nine editors pass the task.}
  \label{fig:supp_ex_g1}
\end{figure*}

\begin{figure*}[t]
  \centering
  \includegraphics[width=\textwidth]{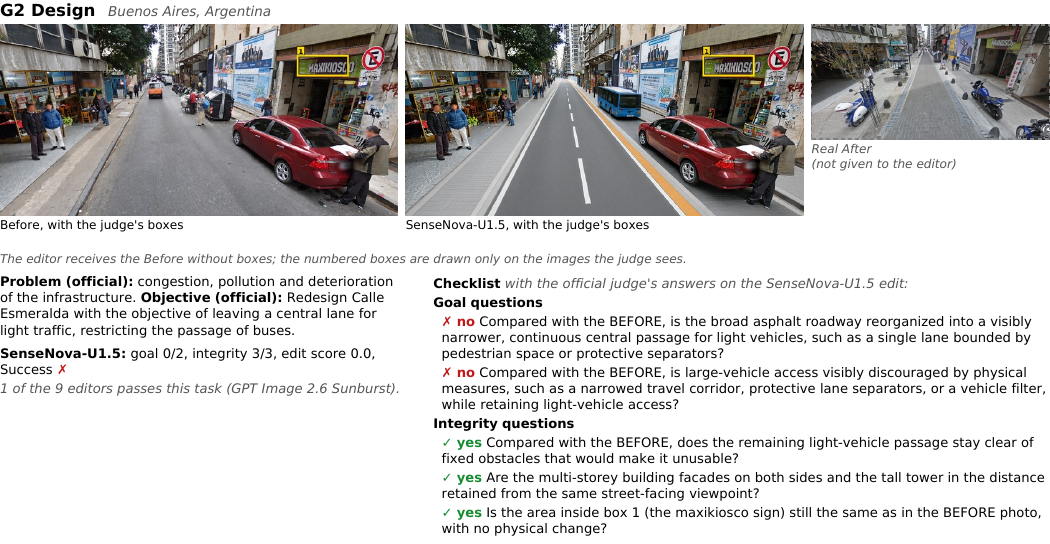}
  \caption{\Gtwo Design example, with the documented problem and objective. The aligned Before and the edit of SenseNova-U1.5, the second-best editor of \cref{tab:track2}, are shown as the judge sees them, with the numbered boxes that the questions name; the editor receives the Before without boxes and never receives the real After, shown for reference only (dashed frame). Below: the full checklist with the answers of the official judge, the goal and integrity rates, edit score and Success of the edit, and how many of the nine editors pass the task.}
  \label{fig:supp_ex_g2}
\end{figure*}

\Cref{fig:supp_ex_u1,fig:supp_ex_u2,fig:supp_ex_u3,fig:supp_ex_g1,fig:supp_ex_g2} show one real
question or task of each of the five tasks, each from a different sample.
Every image a model receives is marked as input; the real After is also shown where the task
does not give it to the model (\Uthree, \Gone and \Gtwo).

\paragraph{Track~1.}
Each Track~1 question has a key that the photos and the documentation settle, yet the five
best MLLMs give 11 wrong answers out of 15, and 10, 11 and 10 of all 13 MLLMs fail the three
questions.
Their errors are those of \cref{sec:exp_track1}: in \Uone (\cref{fig:supp_ex_u1}), three of the
five report a change to an entrance sign that is the same in both photos and two credit the new
play equipment to a goal the project did not pursue; in \Utwo (\cref{fig:supp_ex_u2}), they count
an unchanged crossing as changed or credit the removed crossing to turning conflicts; and in
\Uthree (\cref{fig:supp_ex_u3}), they pick the speed hump and the zebra crossing, which the
project built for other objectives and which do not separate pupils from traffic, and two of
them miss the bollard edge that is required.

\paragraph{Track~2.}
SenseNova-U1.5, the second-best editor, fails both tasks on several questions.
In \Gone (\cref{fig:supp_ex_g1}), it paves the street, plants the tree and clears both parked
cars, but puts the flower planter where the café terrace should be (box 3) and leaves the car in
the planter's place (box 4), so the six goal questions on these two boxes are answered no; the
new tree also covers the chemist's sign that must stay (box 5).
In \Gtwo (\cref{fig:supp_ex_g2}), the objective is a single lane for light traffic that keeps
buses out; it repaints the street as a wide two-lane road with a bus lane and a bus, so neither
goal question is met.
Two of the nine editors pass the \Gone task, and one passes the \Gtwo task.

\begin{figure*}[t]
  \centering
  \includegraphics[width=\textwidth]{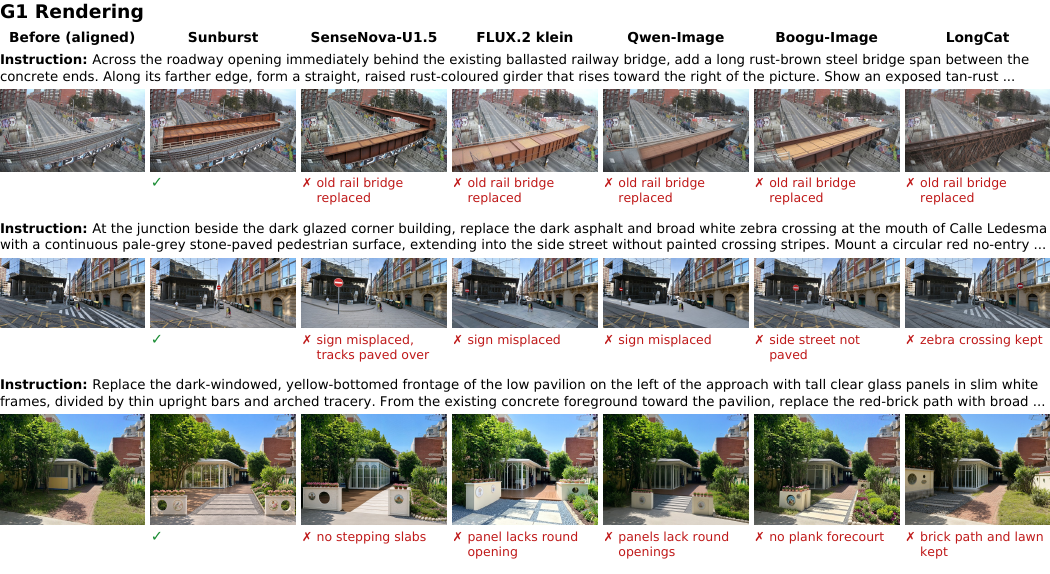}
  \caption{\Gone Rendering on three tasks that at least five of the six editors shown fail. Above each row: the instruction (shortened with ``...''). Columns: the aligned Before \Bsyn, which every editor receives, and the edits of six of the nine editors; Lance 3B, OmniGen2 and BAGEL 7B MoT are not shown. Under each edit, a check marks Success under the official judge, and a cross marks a task with at least one checklist question answered no, followed by what failed. \emph{Sunburst}: GPT Image~2.6 Sunburst; \emph{FLUX.2 klein}: FLUX.2 klein 4B; \emph{Qwen-Image}: Qwen-Image 2.1 Turbo; \emph{Boogu-Image}: Boogu-Image 0.1 Edit Turbo; \emph{LongCat}: LongCat-Image-Edit.}
  \label{fig:supp_qual_g1}
\end{figure*}

\begin{figure*}[t]
  \centering
  \includegraphics[width=\textwidth]{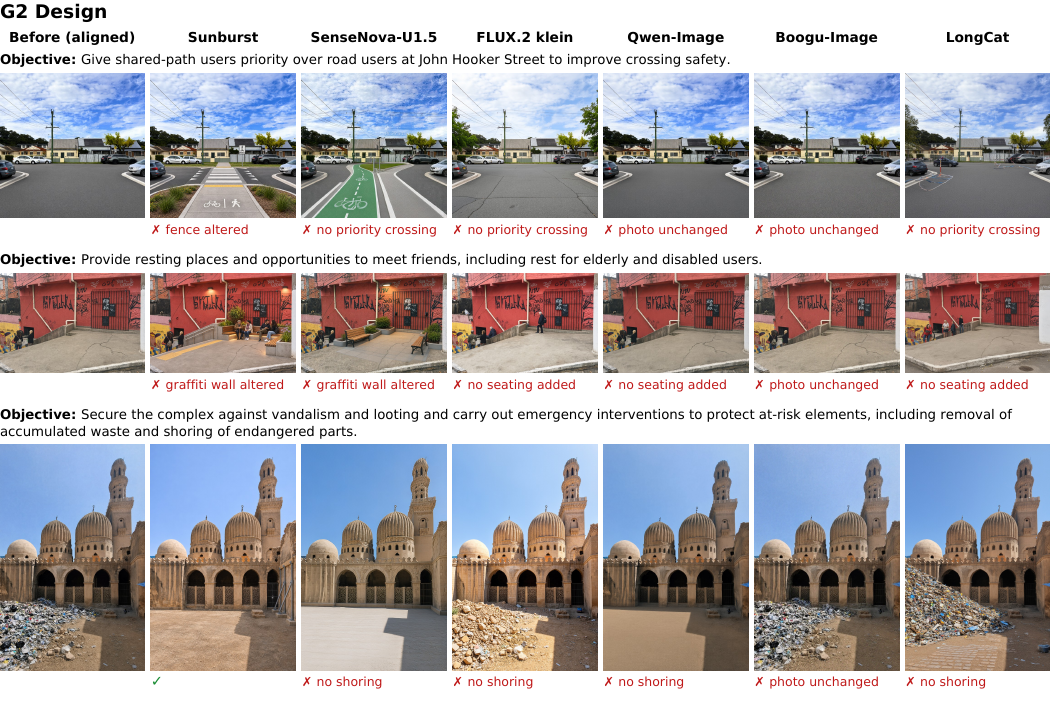}
  \caption{\Gtwo Design on three tasks that at least five of the six editors shown fail. Above each row: the documented objective. Columns: the aligned Before \Bsyn, which every editor receives, and the edits of six of the nine editors; Lance 3B, OmniGen2 and BAGEL 7B MoT are not shown. Under each edit, a check marks Success under the official judge, and a cross marks a task with at least one checklist question answered no, followed by what failed. \emph{Sunburst}: GPT Image~2.6 Sunburst; \emph{FLUX.2 klein}: FLUX.2 klein 4B; \emph{Qwen-Image}: Qwen-Image 2.1 Turbo; \emph{Boogu-Image}: Boogu-Image 0.1 Edit Turbo; \emph{LongCat}: LongCat-Image-Edit.}
  \label{fig:supp_qual_g2}
\end{figure*}

\paragraph{Six editors on more tasks.}
\Cref{fig:supp_qual_g1,fig:supp_qual_g2} show three \Gone and three \Gtwo tasks that at least
five of six editors fail.
In \Gone, GPT Image~2.6 Sunburst passes all three tasks, while the other editors replace what
the instruction keeps (the existing rail bridge), place an element in the wrong spot (the
no-entry sign) or leave out a requested element (the round openings of the entrance panels).
In \Gtwo, FLUX.2 klein 4B, Qwen-Image 2.1 Turbo, Boogu-Image 0.1 Edit Turbo and
LongCat-Image-Edit leave the photo almost unchanged or add nothing that serves the objective.
GPT Image~2.6 Sunburst designs an intervention for each objective; it alters an element that
must stay in two tasks (a fence, a graffiti wall) and passes the third, where it clears the
waste and shores the walls. SenseNova-U1.5 changes the place in all three tasks but misses the
priority crossing and the shoring, and alters the graffiti wall.

\section{Release}
\label{sec:supp_datasheet}
Upon acceptance, we will release, per sample, the clean aligned Before, the real After, the
setting, objectives and boxes; the Track~1 tasks and keys; the Track~2 tasks and checklists; and the Track~2 judge
with its prompt and settings. The annotations, tasks, keys, checklists and evaluation code are released under
CC BY 4.0. The images are released for non-commercial research use under the terms of their sources: a manifest
lists, for each image, its original URL, credit, licence status and the edits we applied, and any image is removed
at the request of its rights holder, while its annotations and source URL remain available.
An evaluation kit, released with them, fixes the protocol. It lists the tasks and checks a submission before
scoring: every Track~1 question needs a readable answer line, and every Track~2 task needs
exactly one readable image whose shorter side is at least 256 pixels and whose aspect ratio is
within 10\% of the input. Missing answers and images are scored as wrong, so skipping hard
tasks cannot raise a score. The kit runs the Track~2 judge and scores both tracks; every data
file is listed with its hash, and the box drawings can be re-rendered byte for byte with the
pinned image library.

\section{Collection}
\label{sec:supp_mining}

\paragraph{Models.}
The agents are LLM sessions with tools, including Codex sessions with GPT-6 Astra; web
searches for published pairs and part of the writing are done by hand in ChatGPT~6 chats.
Agents screen and explore the official sources and extract the project records, and
ChatGPT~6 searches for the projects behind published pairs.
An image editing model, Nano Banana~2 (Gemini~3.1 Flash Image), cleans the After and builds the aligned
Before, which the rule-based program and a reviewing agent check.
Boxes and labels are drafted by the agents and in ChatGPT~6, then checked by the rule-based
program and audited by a reviewing agent.
The \Gone instructions, \Gtwo prompts and checklists are drafted by the agents and in
ChatGPT~6 and checked by the rule-based program.
In the final audit, the checks are run by agents that did not create the samples.
\Cref{tab:construction_models} summarizes the drafting and checking roles of each stage.

\begin{table*}[t]
  \centering
  \footnotesize
  \setlength{\tabcolsep}{5pt}
  \begin{tabular}{@{}ll>{\raggedright}p{0.25\textwidth}>{\raggedright\arraybackslash}p{0.27\textwidth}@{}}
    \toprule
    Stage & Output & Drafted by & Checked by \\
    \midrule
    Collection & project records, photo pairs & Codex agents (GPT-6 Astra), ChatGPT~6 & reviewing agent \\
    Viewpoint alignment & aligned Before & Nano Banana~2 & rule-based program, reviewing agent \\
    Regions and labels & boxes and labels & agents, ChatGPT~6 & rule-based program, reviewing agent \\
    Tasks, Track~1 & questions and keys & rule-based program; agents (distractor boxes) & reviewing agent \\
    Tasks, Track~2 & instructions, prompts, checklists & agents, ChatGPT~6 & rule-based program, reviewing agent \\
    \quad Final audit & re-check of boxes and questions & -- & agents that did not create the samples \\
    \bottomrule
  \end{tabular}
  \caption{Who drafts and who checks the output of each stage of construction (\cref{fig:pipeline}). After these checks, a human accepts, edits or returns the result (in Collection, the reviewing agent suggests keeping or dropping each pair); the final audit closes the Tasks stage. Nano Banana~2 is Gemini~3.1 Flash Image. Scene types and domains, used for analysis only, are labelled by ChatGPT~6 (\cref{sec:supp_analysis}).}
  \label{tab:construction_models}
\end{table*}

We collect raw data in two routes, which differ only in where the search starts.

\emph{From an official source.}
One official website lists many projects.
An agent enumerates the site and selects the projects that it documents with evidence; for each project, a fresh agent session extracts the Before/After photos it
publishes.
Such photos are taken years apart, usually from another position, height or zoom, so each
pair records the stable landmarks visible in both photos and how the viewpoints differ.
A human keeps a pair only if both photos clearly show the same place, in the right order, with a
substantive change and enough shared context to line them up; close-ups, pairs with nothing
in common (\eg, demolish and rebuild) and tiny or text-covered images are removed.
A moderate shift of viewpoint is kept, because the Before is later aligned to the After
(\cref{sec:before}).
The two agent prompts of this route are excerpted below; omitted text is marked [...].
\begin{promptquote}
[Exploration] Explore exactly one official website as a source container. An
individual urban intervention project inside that website is a sub-source
candidate. Do not treat the first project page as the source and do not choose a
random project.\\
Official source URL: <official source URL>\quad Official domains: <domains>\\[3pt]
1. Broad enumeration: inspect official project indexes, directories, categories,
pagination, archives, search surfaces, and sitemaps when available. Canonicalize
URLs and deduplicate projects. Do not stop after finding one useful project.\\
2. Deep inspection: screen the enumerated projects for urban-intervention
relevance, lifecycle evidence, before/after potential, illustrative media,
location evidence, access, and provenance. Deep-inspect up to 20 of the best
evidence-backed projects. [...]\\
Use the source's native language for project names, local aliases, intervention
terms and before/after or completion terms [...].\\
{}[...] assign `recommendation: high' [...] only when all of these criteria have
direct evidence:\\
- the project is an urban intervention on an official project page;\\
- a supported project description and project location are present;\\
- at least one lifecycle stage is evidenced;\\
- at least one same-site before/after pairability signal is evidenced;\\
- at least one illustrative `before\_candidate' and at least one illustrative
`after\_candidate' are distinct real photographs [...];\\
- every project and media claim resolves to an evidence record.\\
A rendering, map, plan, diagram, or unknown image cannot satisfy the real-photo
Before/After seed criterion. [...]\\
Never strengthen the source's language. A proposed, planned, rendered, expected,
or claimed outcome is not a completed or independently verified outcome. [...]
Never invent a fact to satisfy a required field, threshold, or desired candidate
count.
\end{promptquote}
\begin{promptquote}
[Extraction] Process exactly the `current\_project\_id' [...]. Treat the official
project page as a collection surface, not as a single sample. Inspect the page,
declared project media surfaces, galleries, project documents, and reachable
evidence-linked pagination or continuation surfaces. Enumerate all credible
real-photo Before/After opportunities before choosing pairs.\\[3pt]
Return up to 20 independently useful pairs for this one project. A pair is useful
when located project and media evidence supports the same project and site
segment, chronology, visible intervention overlap, and enough stable landmarks for
a human comparison. [...]\\
- record stable landmarks, chronology, viewpoint differences, uncertainty, and
pair confidence separately; [...] never use visual appearance alone to establish
temporal order, and never invent an exact date; [...]\\
Build the once-per-project `project\_record' [...]. Every non-null project fact
must cite evidence in the current task or validated supplemental official
evidence. Preserve unsupported description, need, objectives, components,
constraints, agency, lifecycle events, and outcomes as null or empty; never
complete them from memory. [...]\\
An `abstain' result is valid; unsupported invented detail is not valid.
\end{promptquote}

\emph{From a Before/After pair.}
We also start from published pairs that show a place from the same street-level position at
two dates.
These pairs are already well aligned, but the project behind the change is unknown.
For each pair, an agent fills a fixed query template with the pair's caption, its image link
and the search languages of its country; pairs are queued so that under-represented regions are
searched first.
Each query is run by hand in a ChatGPT~6 chat with web search.
ChatGPT~6 opens the image, names landmarks visible in both photos and the visible changes, searches the web in the local language and in English, and reports the
project, its official page or document, its objectives quoted in the original language, the
problem it addressed if a source states it, and evidence that the photographed spot lies
inside the project, with the full URL after every quote and claim.
When the image cannot be opened or the answer is incomplete, the human attaches the image or
asks again in the same chat; pairs for which no reliable source is found are dropped.
An agent then extracts the project record from each answer.
The query template is excerpted below; omitted text is marked [...].
\begin{promptquote}
I am documenting an urban intervention shown in a before/after street-level image pair [...].\\
Location caption: "<caption>".\\
Composite image (Before on top, After below[...]): <image URL>\\
Please open the image if you can. [...] name 2 landmarks visible in both halves, and list 2-6 visible changes (what it was before, what it is after). [...]\\[3pt]
Please search the web (in <languages>) and find:\\
1. The exact project (or projects) that produced the change at THIS location between those
years. [...]\\
2. The official project page or document (city/government, transport agency, project owner or
implementing organisation).\\
3. Project owner, implementing organisation, designers/contractors if documented, completion
date or year, and the project phase.\\
4. The project's OFFICIAL OBJECTIVES / purpose, quoted VERBATIM in the original language [...].
Do not paraphrase and do not count news articles or community statements as official
objectives. A list of works ("new paving and benches") is not an objective.\\
5. Initial conditions / the problem the project addressed, only if a source states it.\\
6. Evidence that the photographed spot is inside the project: street names, block or house
numbers, landmarks named in the source.\\[3pt]
FORMAT: after EVERY quote and EVERY claim, write the source on its own line as
"Full URL: https://..." in plain text. [...]\\
If you cannot find a reliable source, say so plainly and list what you checked. Never guess a
project name, date or quote; mark every uncertain item as 'unverified'.
\end{promptquote}
Pairs whose project or official objective cannot be established, and pairs whose change is
only paint or whose After is still under construction, are dropped.

\emph{One record for both routes.}
Each pair ends with a project record: the project and its responsible body, the problem it
addresses, its location and its official objectives, each written as one sentence from its source and backed
by quotes from that source and linked to it.
Records mined from official sites may also list the project's components, constraints and
documented outcomes.
An agent then suggests accepting or rejecting each pair with a reason, and a human makes
the final selection; near-duplicate images are removed.
From this point on, both kinds of pairs follow the same pipeline.

\section{Rule-based Program}
\label{sec:supp_rules}
The rule-based program is fixed code with no model.
Together with a reviewing agent, it screens the drafts of each stage before the human
decides; a draft that fails a check returns to the agent with the rule it broke, and the
program never accepts a draft.
\Cref{tab:rule_checks} lists its checks in the stages where the main paper describes its role:
it checks every aligned Before against the published Before and the real After, it checks the
box layout and that unchanged boxes match across the two photos, and it renders the Track~1
questions and computes their keys from the labels.
The image checks compare blurred, downsized copies of the photos, so that re-rendering noise
is not counted as change.

\begin{table*}[t]
  \centering
  \footnotesize
  \setlength{\tabcolsep}{5pt}
  \begin{tabular}{@{}ll>{\raggedright\arraybackslash}p{0.62\textwidth}@{}}
    \toprule
    Stage & Check & Rule \\
    \midrule
    Viewpoint alignment & reverted changes & each changed element of \Bsyn differs from \Areal (the change was reverted) \\
     & scene drift & outside the changed elements, \Bsyn stays close to \Areal \\
     & color shift & outside the changed elements, the colors of \Bsyn match those of \Areal \\
     & registration & outside the changed elements, the edges of \Bsyn and \Areal line up \\
    \midrule
    Regions and labels & box size & every box covers a visible element, above a minimum width and height \\
     & box spacing & no two boxes overlap, and a gap separates their nearest edges \\
     & box count & a maximum number of boxes per sample, with at least two changed and one unchanged box \\
     & unchanged match & each unchanged box shows the same content in \Bsyn and \Areal \\
    \midrule
    Tasks & Track~1 questions & the questions and the numbered boxes are rendered from the boxes and labels, and the keys are computed from the labels; no change is described in words \\
    \bottomrule
  \end{tabular}
  \caption{Checks of the rule-based program.}
  \label{tab:rule_checks}
\end{table*}

\section{Viewpoint Alignment}
\label{sec:supp_before}

\paragraph{Cleaning.}
Published photos often come as composites with captions and logos, and some are small.
Composites are cut into panels, and an image editing model removes captions, logos and noise
and upscales small photos, with a drift check so that \Areal still shows the real built project.

\paragraph{Three cases.}
\Bsyn is built with the lightest edit that suffices.
(i) \emph{Already aligned}: when the published pair shares a viewpoint, \Breal is only cleaned.
(ii) \emph{Alignable}: when \Breal can be brought into the viewpoint of \Areal, it is cleaned and
aligned.
(iii) \emph{Otherwise}: the state shown in \Breal is rendered in the viewpoint of \Areal.
In every case \Bsyn has a photographed source; none is written from text alone.

\paragraph{Checks, suggestions and human decision.}
Every \Bsyn is checked by the rule-based program and a reviewing agent: the agent verifies
that each changed element shows its old state as in \Breal and the record, that the viewpoint
matches \Areal, and that nothing unrelated was added, and the rule-based program checks the Before
by image statistics (\cref{sec:supp_rules}).
When a check fails, the prompt is revised (wrong content) or a new seed is drawn (bad rendering).
A reviewing agent then suggests fixes, marking faulty areas with boxes and notes, or asks
for a new generation; it never accepts a Before.
A human decides in a review interface, accepting the Before or requesting targeted fixes: marking the areas to correct with a note, marking what to keep or
ignore in \Breal, regenerating, cleaning and aligning \Breal, or realigning the viewpoint;
each fix is checked again before the human decides.
Pairs whose Before cannot be made faithful are dropped.

\section{Regions, Questions and Checklists}
\label{sec:supp_items}

\paragraph{Track~1 questions.}
The questions are rendered from the boxes and labels, with numbered boxes drawn on the
photos and no change described in words.
\Uone questions name one goal (called the \emph{priority} in the prompt) and ask which boxes changed for it.
An agent adds \emph{distractor} boxes: unchanged elements related to the goal, so that the
model cannot answer by selecting every box shown.
For projects with a single objective, some questions name a goal the project did not
pursue, whose answer is \texttt{none}; all \Uone questions of such a sample are scored
together.
\Utwo lists the documented objectives, with objectives the project did not pursue added as
extra options when a project states only one, and checked not to fit any change.
\Uthree shows only the Before and asks, for one objective, which boxes must change; boxes
changed only for the project's other objectives (unrelated to this one) are wrong picks, and
an agent adds distractor boxes where the sample has no such box.

\paragraph{Track~2 prompts and checklists.}
\emph{\Gone.}
The instruction is written from the changed boxes: what to change, where (located by
landmarks visible in the Before) and how it looks afterwards, including the removal of
objects that the change replaces, and it ends with ``Keep everything else unchanged.''
Its goal questions ask, per changed box, about the requested look (one to four), plus one
question on the removal of replaced objects where there are any; its integrity questions ask whether the main
landmarks and each unchanged box are kept.

\emph{\Gtwo.}
The prompt gives the setting, written from the Before only, the documented problem and the
objective, copied from the project record (a few bracketed words complete a fragment where
needed), but never the components or position of the real design.
Objectives that depend on each other (one cannot be seen without the other) form one task.
The checklist is written from the documentation and the Before, before the After is opened.
For each objective, goal questions ask whether the objective is visibly met and accept
several forms of it, naming a place only when the documentation does.
Integrity questions forbid implausible placement (in traffic lanes, in front of entrances)
and check that the main landmarks and every unchanged box are kept.

\paragraph{Agents, review and quality control.}
Each sample goes through a chain of drafting agents and reviewing agents in separate sessions, one
stage per output (boxes, labels, \Uone distractor boxes or goals the project did not pursue, \Uthree distractor
boxes, Track~2); a drafting agent works in one session per sample.
Every draft of boxes passes the checks of the rule-based program (\cref{sec:supp_rules}) before
the reviewing agent and the human see it.
A reviewing agent screens each sample's boxes and questions and proposes fixes, and a human
reviews every box one by one in an interface that shows the aligned pair next to the published photos,
correcting, redrawing or deleting boxes and labels; a sample can be approved only after all
checks pass.
After an edit or a rejection, the sample returns to the agent, which checks the boxes and the
checklist again, reports what is missing and proposes further candidates; the human reviews
again until approval.
After the build, a human conducts a final audit assisted by agents that did not create the
samples: the agents re-check every box and every Track~2 question against the photos; the human corrects the boxes found wrong and excludes the
samples that cannot meet the rules (\eg, no unchanged region in common between the two
photos).

\paragraph{Human verification protocol.}
Human decisions are verifications against sources, not judgements of opinion.
\emph{Selection}: a pair is kept only if both photos are real and show the same place in the
right order, the change is substantial and visible, enough of the place stays the same, and the
record states a purpose.
\emph{Before}: the aligned Before \Bsyn is compared with \Breal and \Areal, and is accepted, sent
back with marked areas and a note, or dropped.
\emph{Boxes and labels}: every box is reviewed one by one with the published photos alongside,
and corrected, redrawn or deleted; a change is linked to an objective only where the
documentation states it.
\emph{Tasks}: questions and checklists are checked against the documentation and the photos.
Doubt is resolved by the conservative option: an uncertain pair is dropped, an unsupported link
is marked \emph{undocumented}, and a change that is reasonable but not needed is marked
\emph{acceptable} and left out of scoring.

\section{Evaluation Protocol Details}
\label{sec:supp_protocol}
This section gives the full question formats and scoring rules summarized in \cref{sec:protocol}.

\paragraph{Track 1 questions.}
A question shows the photo(s) with numbered boxes, the same numbers on both photos, and a
short brief: the setting and, for \Uone and \Uthree, the goal the question is about.
The change is never described in words; the model must find it by comparing the photos, and
the boxes mix changed and unchanged elements.
The model may reason freely and ends its reply with one line, \texttt{Answer: \ldots}.
\Uone asks which boxes changed for the goal; wrong picks include unchanged boxes, boxes
changed for another objective, and \emph{distractor} boxes, unchanged elements related to the goal, and for a project with a single objective a
question also names a goal the project did not pursue, whose answer is \texttt{none}.
\Utwo asks for one letter per box, the objective that the documentation ties to the change, among the documented objectives, ``Not a documented
objective'' and ``No change here'', plus objectives the project did not pursue when a project
states only one.
\Uthree shows only the Before and asks which boxes must change for one objective;
wrong picks include boxes changed only for the project's other objectives and, where there
are none, \emph{distractor} boxes, and the key separates \emph{required} boxes from
\emph{acceptable} ones, where a change would also be reasonable.
In 40 of the 1,386 \Uthree questions, objectives that cannot be told apart from the Before
alone are asked together; a box is then required if at least one of them requires it.
Every key is grounded in the project rather than in a guess about its purpose: which
elements it changed, as a human verified on both photos, and which objective each change serves,
linked only where its documentation supports it (\cref{sec:pipeline,sec:protocol}).
A Track~1 score therefore measures agreement with the documented project, not with an
annotator's own reading of what the project was for.

\paragraph{Track 1 prompts.}
Each question is one user message with no system prompt: the photo(s) first, then the text.
The boxes are drawn on the photos in yellow with their numbers; \Uone and \Utwo attach \Bsyn
(image~1) and \Areal (image~2), and \Uthree attaches \Bsyn only.
Every text starts with ``Project brief:'' and the setting sentence, followed for \Uone by the
goal and for \Uthree by ``Objective for this question:'' and the objective.
The rest of the text is fixed per task, with angle brackets marking what is filled in:
\begin{promptquote}
[\Uone, \Utwo] Image 1 is the site before the project; image 2 is the same site after it.
The same numbered boxes are drawn on both photos. Each numbered box marks the same part of
the scene in both photos (the photos may be slightly shifted).\\[3pt]
[\Uone] Which marked regions show a change made for the priority stated in the brief? A
region counts only if it changed between the Before and After photos AND that change serves
this priority. Select all that apply. Think it through, then end with a line 'Answer:
\textless{}numbers\textgreater{}' listing every correct region number, separated by commas
(e.g.\ 'Answer: 2, 5'). If no region qualifies, end with the line 'Answer: none'.\\[3pt]
[\Utwo] Assign each marked region to the objective its change serves. Use 'No change here'
for a region that did not change, and 'Not a documented objective' for a change that serves
none of the listed objectives. A letter may be used more than once, and some letters may be
unused.\\
Objectives:\\
A. \textless{}objective or option\textgreater{}\quad B. [...]\\
Think it through, then end with a line 'Answer: 1-\textless{}letter\textgreater{},
2-\textless{}letter\textgreater{}, [...]'.\\[3pt]
[\Uthree] The image shows the site before the project, with numbered boxes. The photo shows
the site BEFORE the project; the result is not shown. Each numbered box marks a part of the
site. Which marked regions would the project have to change to achieve the objective stated
in the brief? Regions that this objective does not require changing must not be selected.
Select all that apply. Think it through, then end with a line 'Answer:
\textless{}numbers\textgreater{}' [...].
\end{promptquote}
The last sentence of \Uone is part of all 903 \Uone questions, whether or not the answer is
\texttt{none}, so it does not reveal the answer.
In \Utwo, ``No change here.'' and ``Not a documented objective.'' are lettered options shuffled
among the objectives.
For the sample of \cref{fig:teaser}, the \Utwo options are: A.~Separate turning traffic and
reduce excessive vehicle speeds. B.~No change here. C.~Make pedestrian crossings safer and more
accessible. D.~Not a documented objective. E.~Maintain traffic flow and prevent congestion at
Menokin Drive. F.~Provide a safe, dedicated facility for people bicycling along the corridor.
The joint \Uthree questions say ``the objectives stated in the brief'' and ask for every region
that at least one of them requires changing.

\paragraph{Track 1 scoring.}
\label{sec:supp_t1_scoring}
Unless stated otherwise (None, Group and Change below), scores are computed per question and
averaged over the questions of a task; every score
in the tables is this average in percent, computed at full precision and rounded half up to
one decimal.
A reply without a readable \texttt{Answer:} line is counted, with Exact and F1 equal to 0.
For a set of picked boxes $P$ and a set of key boxes $K$, let
\begin{equation}
  \mathrm{TP}=|P\cap K|,\quad \mathrm{FP}=|P\setminus K|,\quad \mathrm{FN}=|K\setminus P|,
\end{equation}
\begin{equation}
  \mathrm{F1}(P,K)=\frac{2\,\mathrm{TP}}{2\,\mathrm{TP}+\mathrm{FP}+\mathrm{FN}},
\end{equation}
with $\mathrm{F1}=1$ when $\mathrm{TP}+\mathrm{FP}+\mathrm{FN}=0$ (a correct \texttt{none}).

\emph{\Uone Recognition.} The key $K$ is the set of boxes changed for the goal, empty for a
goal the project did not pursue (answer \texttt{none}, $P=\emptyset$).
\begin{equation}
  \mathrm{Exact}=\mathbf{1}[P=K],\qquad \mathrm{F1}=\mathrm{F1}(P,K).
\end{equation}
\emph{None} is the Exact averaged over the questions with $K=\emptyset$ only.
The \Uone questions of a sample that has a \texttt{none} question form a group;
\emph{Group} is the share of groups whose questions are all exact, so that neither ``pick every
changed box'' nor ``always \texttt{none}'' can pass.

\emph{\Utwo Attribution.} Each box $b$ has one key letter $a_b$, the objective that the
documentation ties to its change, and the model picks one letter $\ell_b$; every letter stands
for a class: a documented objective, ``Not a documented objective'' or ``No change here''.
A change that serves several objectives is credited for each of them in \Uthree, through its
required and acceptable labels.
\begin{equation}
  \mathrm{Exact}=\mathbf{1}\bigl[\forall b:\ \ell_b=a_b\bigr].
\end{equation}
F1 is the macro F1 over the classes of the question: a box counts as a true positive of its class
if $\ell_b=a_b$, and otherwise as a false negative of the class of $a_b$ and a false positive of
the picked class; F1 is computed per class as above
and averaged over the classes that occur in the key or the answer of the question.
\emph{Change} pools all boxes of all \Utwo questions into one binary decision, changed or not: a
box is changed in the key if $a_b$ is not ``No change here'', and changed in the answer if the
picked letter is not ``No change here''; Change is the F1 of these pooled counts (micro F1).

\emph{\Uthree Planning.} The key has required boxes $R$ and acceptable boxes $R^{+}$ (a change there is
reasonable but not needed); the model sees only the Before.
\begin{equation}
  \mathrm{Exact}=\mathbf{1}[R\subseteq P\subseteq R\cup R^{+}],
\end{equation}
\begin{equation}
  \mathrm{TP}=|P\cap R|,\ \mathrm{FP}=|P\setminus(R\cup R^{+})|,\ \mathrm{FN}=|R\setminus P|,
\end{equation}
so an acceptable box is neither rewarded nor penalised.
F1 uses these counts; \emph{Prec.} $=\mathrm{TP}/(\mathrm{TP}+\mathrm{FP})$ and
\emph{Rec.} $=\mathrm{TP}/(\mathrm{TP}+\mathrm{FN})$ are computed per question and averaged over the
questions where they are defined (macro average).

\emph{Track~1.} The Track~1 Exact (F1) is the unweighted mean of the three task Exacts (F1s):
\begin{equation}
  \mathrm{Exact}_{\text{T1}}=\tfrac13\bigl(\mathrm{Exact}_{\Uone}+\mathrm{Exact}_{\Utwo}+\mathrm{Exact}_{\Uthree}\bigr).
\end{equation}

\paragraph{Track 2 prompts.}
A task gives the editor the clean \Bsyn, without boxes, and a text prompt, and expects the
same photo, in the same frame, after the intervention; the real After is never shown to the
editor.
Each editor produces one output per task, which is resized to the output size of the task
file; the open-weight editors also use the task's seed, while the GPT Image endpoint takes no
seed and is asked for the aspect ratio closest to the output size.
\Cref{tab:t2_settings} lists the settings of each editor.
The \Gone instruction is written from the changed boxes: what to change, where (by landmarks
in the Before) and how it looks afterwards, including the removal of what the change
replaces, and it ends with ``Keep everything else unchanged.''
The \Gtwo prompt gives the setting, the documented problem and the objective, copied from the
project record, and asks for the place after a real project that achieves the objective; it never
states the components or position of the real design.
Each \Gtwo task gives one objective, or several objectives that depend on each other.

\paragraph{Track 2 example.}
For the sample of \cref{fig:teaser}, the editor receives the clean \Bsyn and one of the
following texts.
\begin{promptquote}
[\Gone] Resurface the roadway in dark asphalt. Along the middle of the road as it approaches
the bend, replace the faded center divider and worn lane markings with fresh, parallel yellow
center markings. On the near right side, add a white diagonally hatched buffer bounded by two
solid white lines, separating the motor-traffic lanes from the curbside bicycle lane. Place
white flexible separator posts within the hatched buffer. At the distant striped crossing, add
a raised concrete refuge island in the road center and position yellow marker posts along it.
Keep everything else unchanged.\\[3pt]
[\Gtwo, objective 1 of 3] This photo shows a place before a project. Place: A broad paved
street bends ahead, bordered by a wooded green bank on the left and a sidewalk with a grass
verge and brick residences on the right. Problem the project addresses (official): Residents
identified difficult crossings, excessive speeds, accessibility deficiencies, park access needs
and a lack of bicycle facilities. Official objective: Separate turning vehicles from through
traffic and reduce excessive speeds through the narrower road layout. Edit the photo to show
the same place, from the same viewpoint, after a real project that achieves this objective.
Make a plausible physical change; keep the buildings, the viewpoint and everything unrelated
to this objective unchanged.
\end{promptquote}
The judge receives the checklist as one numbered list, inserted at \{questions\} in the prompt
of \cref{sec:supp_judges}; we group it here by kind.
This \Gone checklist has six goal questions, one or two per changed box (\eg, ``Box 3: Are white flexible
separator posts installed within the hatched buffer?''), and five integrity questions, on the
main landmarks and on each of the four unchanged boxes.
The \Gtwo task checklist is:
\begin{promptquote}
Goal questions:\\
c1. Compared with the BEFORE, is turning traffic visibly separated from through traffic, for
example by a dedicated turning lane, turn pocket, or another distinct turning space?\\
c2. Compared with the BEFORE, is the motor-traffic layout visibly narrowed or physically
speed-moderated, for example through fewer or tighter lanes, curb extensions, or raised
traffic-calming features?\\[3pt]
Integrity questions:\\
c3. Are the wooded tree line on the left and the brick residences on the right still visible
from the same street viewpoint?\\
c4. Is the area inside box 1 (the crossing warning sign) still the same as in the BEFORE
photo, with no physical change?\\
c5--c7. [the same question for box 2 (the right sidewalk), box 3 (the right curb) and box 4
(the left diamond sign)]
\end{promptquote}
The goal questions accept several designs (a turning lane, a turn pocket or another turning
space) and name no place, since the documentation names none.

\paragraph{Checklist and judge.}
Each task comes with a checklist of yes/no questions, all expected to be answered yes; short
factual questions are easier to answer reliably than a holistic rating, and each answer can
be checked on its own.
\emph{Goal} questions ask whether the request was met: for \Gone, the requested look of each
changed box and the removal of what it replaces; for \Gtwo, whether the objective is visibly
met, accepting any suitable form (``a planted roof, rain garden, planted swale, or new
shade-giving planting'') and naming a place only when the documentation does.
\emph{Integrity} questions ask whether the rest was respected: the main landmarks and the
unchanged boxes are kept, and, for \Gtwo, new elements are placed where they can work.
The official judge answers all questions of a task in one call, on \Bsyn and the edit $\hat{A}$ side by
side, with numbered boxes on both photos (when the checklist names boxes) that tell it where to look: the places to edit and
the unchanged areas for \Gone, only the unchanged areas for \Gtwo, so that the judge is not
pointed to a place to build.
It never sees the real After, which would reward copying the real design.
This design divides the score between the checklist and the judge:
each question is short, concrete and visual, and every checklist was reviewed by a human
against the project's documentation and photographs.
The judge reads two photos and answers such questions, and we pin one model, prompt and
provider so that scores are reproducible.
The judge validation runs the official judge and two other judges on four sets of images per
task: the unchanged Before and the unedited real After as the edit, and the edits of a strong
and a weak editor; we report the scores under each judge and how often the judges agree
(\cref{sec:supp_judges}).

\paragraph{Track 2 scoring.}
\label{sec:supp_t2_scoring}
The two kinds of questions catch opposite failures: an editor that returns the Before
unchanged keeps the scene but misses the request, and one that redraws the whole photo may
meet the request but loses the place.
For a task with goal questions $Q_g$ and integrity questions $Q_i$, let $y_q=1$ if the judge
answers question $q$ with the expected answer (yes) and $y_q=0$ otherwise; a missing or
unreadable answer counts as no, and an unjudged edit scores 0 on every question.
\begin{equation}
  g=\frac{1}{|Q_g|}\sum_{q\in Q_g}y_q,\qquad i=\frac{1}{|Q_i|}\sum_{q\in Q_i}y_q,
\end{equation}
\begin{equation}
  \mathrm{Edit}=\frac{2\,g\,i}{g+i},
\end{equation}
\begin{equation}
  \mathrm{Success}=\mathbf{1}\bigl[\,y_q=1\ \ \forall q\in Q_g\cup Q_i\,\bigr],
\end{equation}
with $\mathrm{Edit}=0$ when $g+i=0$.
The harmonic mean is high only when both $g$ and $i$ are; Success is a strict reading of a
complete and clean edit.
Goal, Integrity, Edit and Success are averaged over the tasks of \Gone and of \Gtwo; the Track~2
Edit (Success) is the unweighted mean of the \Gone and \Gtwo values, so that \Gtwo, with more
tasks per sample, does not dominate.
The breakdowns of integrity in \cref{tab:integrity_breakdown} use the yes rate of each question kind: the
unchanged boxes, the main landmarks and, for \Gtwo, the placement of new elements.

\paragraph{Reference row.}
On \Gone the Reference is the real After, resized to the task's output size, since the
\Gone instructions are written from it. On \Gtwo the real After is not a valid answer: it
also carries the changes made for the sample's other objectives. The \Gtwo Reference is
SenseNova-U1.5 with the settings of its main run (50 steps, the task's seed and size), given
the Before (Image-1), the real After (Image-2) and a prompt that lists the changes the built
project made (the sample's \Gone instruction) and asks to recreate in Image-1, in full, those
that serve the task's objective, with the same elements, materials, layout and extent as in
Image-2, leaving out changes that serve a different purpose. The prompt was fixed on 13
tasks before the run on all 1,452. It sees the answer, so it is a reference, not an editor,
and it is not ranked.

\paragraph{Model settings.}
\Cref{tab:t1_settings,tab:t2_settings} list the settings of the evaluated models. Sampling
follows each model card; reasoning is enabled for every MLLM, at high effort where the API
exposes it.

\begin{table}[t]
  \centering
  \footnotesize
  \setlength{\tabcolsep}{2.5pt}
  \resizebox{\linewidth}{!}{%
  \begin{tabular}{@{}llccc@{}}
    \toprule
    Model & Access & Reasoning & $T$ / top-$p$ / top-$k$ & Max tokens \\
    \midrule
    Claude Opus 5.5         & API   & high effort & default          & 32k \\
    GPT-6.1 Sol             & API   & high effort & default          & 32k \\
    Muse Ember              & API   & high effort & default          & 32k \\
    Claude Haiku 5.5        & API   & high effort & default          & 32k \\
    Muse Glimmer 30B        & local & high        & 1.0 / 0.95 / 64  & 32k \\
    Qwen3.8 27B             & local & on          & 0.6 / 0.95 / 20  & 32k \\
    GPT-6 Luna              & API   & high effort & default          & 32k \\
    GLM-5.3 Flash           & API   & high effort & 1.0 / 0.95 / --  & 32k \\
    Gemini 3.1 Flash-Lite   & API   & high effort & 1.0 / 0.95 / --  & 32k \\
    Qwen3.5 9B              & local & on          & 1.0 / 0.95 / 20  & 32k \\
    MiniMax M3.1 Flash      & API   & high effort & 1.0 / 0.95 / --  & 32k \\
    Gemma 4 31B             & API   & on          & 1.0 / 0.95 / 64  & 32k \\
    GLM-4.6V Flash          & local & on          & 0.8 / 0.6 / 2    & 32k \\
    \bottomrule
  \end{tabular}}
  \caption{Track~1 model settings, in the order of \cref{tab:track1}. \emph{API}: through the provider's API on a fixed provider route; \emph{local}: open weights served with vLLM. \emph{default}: the provider's default sampling. \emph{Reasoning}: \emph{high effort} is the reasoning effort set through the API; \emph{high} and \emph{on} are the reasoning settings of the model's chat template. \emph{Max tokens}: output cap for reasoning and answer combined. Photos are resized to a longer side of at most 1,536 pixels.}
  \label{tab:t1_settings}
\end{table}

\begin{table}[t]
  \centering
  \footnotesize
  \setlength{\tabcolsep}{3pt}
  \resizebox{\linewidth}{!}{%
  \begin{tabular}{@{}llcl@{}}
    \toprule
    Editor & Access & Steps & Guidance \\
    \midrule
    GPT Image 2.6 Sunburst      & API   & --  & quality ``high'' \\
    SenseNova-U1.5              & local & 50  & text 4.0, image 1.0 \\
    FLUX.2 klein 4B             & local & 4   & 1.0 (distilled) \\
    Qwen-Image 2.1 Turbo        & local & 8   & 1.0 \\
    Boogu-Image 0.1 Edit Turbo  & local & 4   & 1.0 \\
    LongCat-Image-Edit          & local & 50  & 4.5 \\
    Lance 3B                    & local & 30  & text 4.0 \\
    OmniGen2                    & local & 50  & text 5.0, image 2.0 \\
    BAGEL 7B MoT                & local & 50  & text 4.0, image 2.0 \\
    \bottomrule
  \end{tabular}}
  \caption{Track~2 editor settings, in the order of \cref{tab:track2}, from each model card or official editing script. Open-weight editors are served with vLLM-Omni.}
  \label{tab:t2_settings}
\end{table}

\section{Search Space and Effort}
\label{sec:supp_effort}
The 811 samples are a small, checked part of a much larger search.
Agents explored 467 official sources (agency, city and program websites), and 660 web
searches were run over a pool of 3,300 published Before/After pairs.
Of the 1,725 candidate pairs screened, 894 entered viewpoint alignment, and 811 samples from
651 projects form the benchmark.

\section{Dataset Analysis}
\label{sec:supp_analysis}
\begin{table}[t]
\centering
\small
\setlength{\tabcolsep}{4pt}
\begin{adjustbox}{max width=\columnwidth}
\begin{tabular}{@{}lr@{}}
\toprule
Statistic & Value \\
\midrule
\multicolumn{2}{@{}l}{\textit{Images}} \\
\quad Before/After photo pairs & 811 \\
\quad Short side (px) & median 704 (480--1{,}152) \\
\quad Size (megapixels) & median 1.04 \\
\addlinespace[2pt]
\multicolumn{2}{@{}l}{\textit{Documented objectives}} \\
\quad Objectives & 2{,}442 \\
\quad Objectives per sample & mean 3.0 (1--6) \\
\quad Words per objective & mean 9.5, median 9 \\
\quad Domains & 12 \\
\addlinespace[2pt]
\multicolumn{2}{@{}l}{\textit{Boxes}} \\
\quad Annotated boxes & 5{,}147 \\
\quad Boxes per sample & mean 6.3 (4--12) \\
\addlinespace[2pt]
\multicolumn{2}{@{}l}{\textit{Track 1 (Understanding)}} \\
\quad Questions (U1 / U2 / U3) & 3{,}097 (903 / 808 / 1{,}386) \\
\quad Questions per sample & mean 3.8 \\
\quad Numbered boxes per question & mean 6.4 (3--12) \\
\addlinespace[2pt]
\multicolumn{2}{@{}l}{\textit{Track 2 (Visualization)}} \\
\quad Tasks (G1 / G2) & 2{,}263 (811 / 1{,}452) \\
\quad Judge checklist questions & 16{,}601 \\
\quad Checklist questions per task (G1 / G2) & mean 10.3 / 5.7 \\
\bottomrule
\end{tabular}
\end{adjustbox}
\caption{Statistics of \bench. An \emph{objective} is one documented goal of a project, written as one sentence from its official documentation; a \emph{domain} is the topic it is grouped into (\eg, Safety, Heritage).}
\label{tab:dataset_stats}
\end{table}

\Cref{tab:dataset_stats} summarizes the size of the benchmark.

\paragraph{Labelling.}
Scene types and domains are descriptive labels for analysis; they change no benchmark label
or score.
An LLM, ChatGPT~6, labels the scene type of the Before and the After from both photos, the
setting sentence and the box names, without the project's objectives, so that the label
reflects the place rather than the intervention; commercial streets are split into four
sub-types by an ordered rule over features read from the photos (traffic lanes, median or
tram, storeys, heritage frontage).
Each objective receives one domain, the topic of its main purpose, from a taxonomy we
defined on the objectives, with one domain per objective and explicit tie-break rules: harm
first, then a named transport mode, then a specific domain over a generic one.
Labelling the objectives again gives the same domain to 114 of 117.
Relabelling the same samples agrees on 87/96 scene types and 35/40 commercial sub-types.

\paragraph{Coverage targets.}
We organize coverage along three taxonomies: world region, scene type, and the domain of an
objective's purpose.
The construction pipeline ran in rounds: after each round, coverage was recounted along the
three taxonomies, and the next round searched new sources and pairs for the regions, scene
types, and domains still under-represented.
The reviewing agent that suggests keeping or dropping a pair is told which of them are
under-represented, and a human balances them when making the final selection.

\begin{figure}[t]
  \centering
  \includegraphics[width=\linewidth]{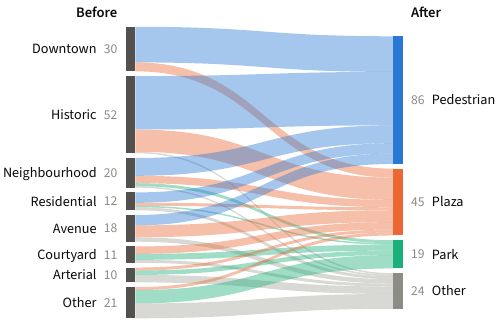}
  \caption{Interventions that change the scene type: Before scene type $\rightarrow$
  After scene type, 174 of 811 samples. Before types with fewer than 10 transitions and
  After types other than Pedestrian, Plaza and Park are grouped as Other.}
  \label{fig:scene_transitions}
\end{figure}

\begin{figure*}[t]
  \centering
  \includegraphics[width=\textwidth]{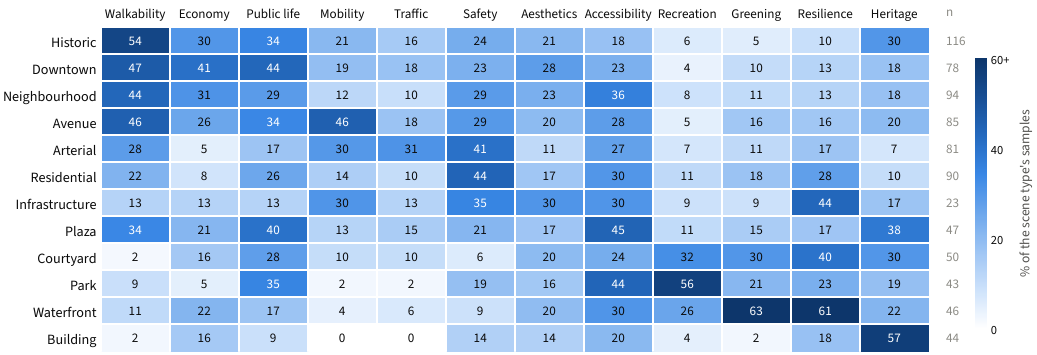}
  \caption{Domains by scene type: share (\%) of the samples of a scene type with at least
  one objective in the domain; $n$ = samples. Scene types with fewer than 20 samples are
  not shown.}
  \label{fig:domain_by_scene}
\end{figure*}

\begin{figure*}[t]
  \centering
  \includegraphics[width=\textwidth]{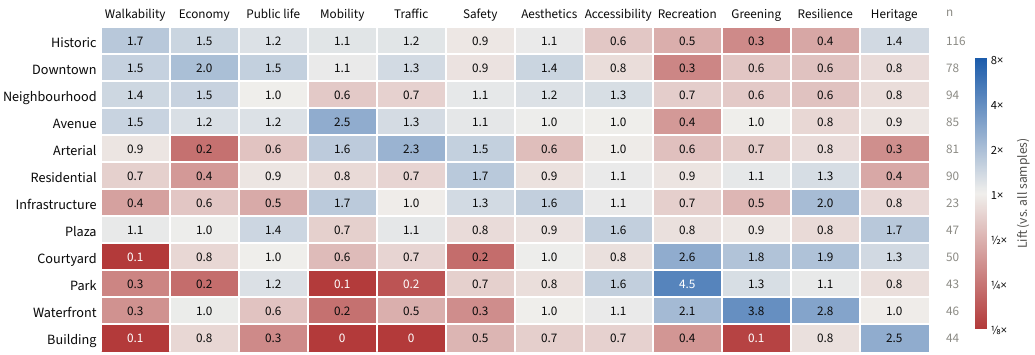}
  \caption{Domains by scene type as lift: share of a scene type's samples with the domain,
  divided by the share over all 811 samples.}
  \label{fig:domain_lift}
\end{figure*}

\paragraph{Places and purposes.}
The 15 scene types range over seven kinds of street, from historic shopping streets to
arterial roads, and courtyards, plazas, waterfronts, buildings, parks, infrastructure and
natural sites (\cref{tab:scene_types}).
\Cref{tab:regions,tab:countries} give the samples by region and by country.
In 174 of 811 samples the intervention changes the scene type, most often turning a
shopping street into a pedestrian street or a plaza (\cref{tab:scene_transitions,fig:scene_transitions}).
Each scene type carries its own purposes (\cref{fig:domain_by_scene}): historic and
downtown streets aim at walkability and public life, residential streets at safety, avenues
and arterial roads at mobility and traffic, waterfronts at greening and resilience, parks at
recreation and buildings at heritage.
\Cref{tab:domains} lists the 12 domains and the Other class, and \cref{fig:domain_lift} shows the
same association as lift.

\begin{table}[t]
\centering
\small
\setlength{\tabcolsep}{3.5pt}
\begin{adjustbox}{max width=\columnwidth}
\begin{tabular}{@{}lrrrr@{}}
\toprule
Region & Samples & \% & Countries & Cities \\
\midrule
East Asia \& Pacific & 288 & 35.5 & 11 & 102 \\
North America & 164 & 20.2 & 2 & 66 \\
Europe \& Central Asia & 158 & 19.5 & 24 & 89 \\
Latin America \& Caribbean & 121 & 14.9 & 7 & 41 \\
Middle East \& Africa & 56 & 6.9 & 9 & 19 \\
South Asia & 24 & 3.0 & 2 & 14 \\
\midrule
Total & 811 & 100.0 & 55 & 331 \\
\bottomrule
\end{tabular}
\end{adjustbox}
\caption{Samples by World Bank region; Middle East \& North Africa and Sub-Saharan Africa are merged.}
\label{tab:regions}
\end{table}

\begin{table}[t]
  \centering
  \footnotesize
  \setlength{\tabcolsep}{3pt}
  \begin{tabular}{@{}>{\raggedright}p{0.25\linewidth} r >{\raggedright\arraybackslash}p{0.56\linewidth}@{}}
    \toprule
    Region & Samples & Samples per country \\
    \midrule
    East Asia \& Pacific & 288 & Australia 89, Japan 71, New Zealand 37, China 31, South Korea 22, Taiwan 20, Hong Kong 8, Singapore 4, Macao 2, Malaysia 2, Vietnam 2 \\
    \addlinespace
    North America & 164 & United States 117, Canada 47 \\
    \addlinespace
    Europe \& Central Asia & 158 & Czechia 18, France 12, Netherlands 11, Italy 10, Germany 9, Portugal 9, Spain 9, United Kingdom 9, Hungary 8, Türkiye 8, Poland 7, Denmark 6, Greece 5, Norway 5, Russia 5, Belgium 4, Finland 4, Ireland 4, Romania 4, Bulgaria 3, Slovenia 3, Sweden 3, Serbia 1, Switzerland 1 \\
    \addlinespace
    Latin America \& Caribbean & 121 & Brazil 38, Mexico 35, Colombia 25, Argentina 13, Chile 7, Peru 2, Nicaragua 1 \\
    \addlinespace
    Middle East \& Africa & 56 & Israel 32, South Africa 8, Jordan 4, Lebanon 3, Tunisia 3, Côte d'Ivoire 2, Egypt 2, Senegal 1, Tanzania 1 \\
    \addlinespace
    South Asia & 24 & India 20, Nepal 4 \\
    \bottomrule
  \end{tabular}
  \caption{Samples per country, grouped by World Bank region (811 samples, 55 countries).}
  \label{tab:countries}
\end{table}
\begin{table*}[t]
\centering
\footnotesize
\setlength{\tabcolsep}{6pt}
\begin{tabular}{@{}llrr@{}}
\toprule
Scene type & Definition & Samples & \% \\
\midrule
Historic & 1--3 lane commercial street with mostly historic or pre-war heritage frontage & 116 & 14.3 \\
Neighbourhood & 1--3 lane low-rise ($\leq$5 storeys) shopping or mixed-use street & 94 & 11.6 \\
Residential & Low-traffic street or lane lined by houses or apartments, no ground-floor shops & 90 & 11.1 \\
Avenue & Commercial street with $\geq$4 traffic lanes, or a median, tram or busway in the middle & 85 & 10.5 \\
Arterial & Arterial, suburban or rural road: traffic lanes dominate; frontages distant, sparse or absent & 81 & 10.0 \\
Downtown & 1--3 lane street dominated by modern blocks of $\geq$6 storeys & 78 & 9.6 \\
Courtyard & Open ground attached to buildings: estate courtyard, school yard, campus, front garden & 50 & 6.2 \\
Plaza & Non-linear hard-surfaced open space: plaza, square, forecourt & 47 & 5.8 \\
Waterfront & Intervention on a water body or its edge: bank, quay, canal, drainage channel & 46 & 5.7 \\
Building & Building exterior: facade, entrance, roof or storefront is the subject & 44 & 5.4 \\
Park & Designed green space for recreation: park, playground, sports ground & 43 & 5.3 \\
Infrastructure & Bridge, footbridge, rail, station, retaining structure, plant & 23 & 2.8 \\
Pedestrian & Linear car-free or shared-surface street with frontages & 7 & 0.9 \\
Natural & Natural landscape: forest, wetland, grassland, farmland, restoration site & 5 & 0.6 \\
Other & No label fits (an entrance staircase, a lobby) & 2 & 0.2 \\
\midrule
Total & & 811 & 100.0 \\
\bottomrule
\end{tabular}
\caption{Scene type of the \emph{Before} photo. No scene type holds more than 14.3\% of the 811 samples.}
\label{tab:scene_types}
\end{table*}

\begin{table*}[t]
\centering
\footnotesize
\setlength{\tabcolsep}{6pt}
\begin{tabular}{@{}llrrrr@{}}
\toprule
 & & \multicolumn{2}{c}{Objectives} & \multicolumn{2}{c}{Samples} \\
\cmidrule(lr){3-4}\cmidrule(l){5-6}
Domain & Definition & $n$ & \% & $n$ & \% \\
\midrule
Walkability & Pedestrian priority: more room and comfort for people on foot & 280 & 11.5 & 255 & 31.4 \\
Public life & Social gathering: places to sit, meet and hold events; community use & 255 & 10.4 & 230 & 28.4 \\
Safety & Traffic safety, personal security, emergencies & 251 & 10.3 & 214 & 26.4 \\
Accessibility & Connectivity between places, public access, barrier-free use & 248 & 10.2 & 231 & 28.5 \\
Heritage & Historic fabric, memory, culture, education & 223 & 9.1 & 181 & 22.3 \\
Resilience & Climate adaptation (flooding, stormwater, heat), energy and basic infrastructure & 203 & 8.3 & 174 & 21.5 \\
Economy & Business, tourism, regeneration, housing, urban development & 190 & 7.8 & 169 & 20.8 \\
Mobility & Cycling and public transit: cycle networks, buses, trams, stations & 185 & 7.6 & 147 & 18.1 \\
Aesthetics & Appearance, image and coherence of a place; placemaking & 170 & 7.0 & 158 & 19.5 \\
Greening & Trees, planting, biodiversity, habitat, ecological restoration & 152 & 6.2 & 133 & 16.4 \\
Traffic & Traffic management: flow, lanes, parking, loading & 122 & 5.0 & 109 & 13.4 \\
Recreation & Play, sport, exercise, health, well-being & 112 & 4.6 & 101 & 12.5 \\
\midrule
Other & Process and governance: participation, works coordination & 51 & 2.1 & 51 & 6.3 \\
\bottomrule
\end{tabular}
\caption{Domains of the 2{,}442 documented objectives. Each objective has one domain; the objective \% sums to 100. A sample counts for a domain when at least one of its objectives has it (out of 811 samples).}
\label{tab:domains}
\end{table*}

\begin{table}[t]
\centering
\small
\setlength{\tabcolsep}{4pt}
\begin{tabular}{@{}lr@{}}
\toprule
Before scene $\rightarrow$ After scene & Samples \\
\midrule
Historic $\rightarrow$ Pedestrian & 36 \\
Downtown $\rightarrow$ Pedestrian & 24 \\
Historic $\rightarrow$ Plaza & 15 \\
Neighbourhood $\rightarrow$ Pedestrian & 12 \\
Avenue $\rightarrow$ Plaza & 8 \\
Avenue $\rightarrow$ Pedestrian & 7 \\
Residential $\rightarrow$ Pedestrian & 7 \\
Downtown $\rightarrow$ Plaza & 6 \\
Neighbourhood $\rightarrow$ Plaza & 5 \\
Courtyard $\rightarrow$ Plaza & 5 \\
Infrastructure $\rightarrow$ Park & 4 \\
Courtyard $\rightarrow$ Park & 4 \\
Waterfront $\rightarrow$ Park & 4 \\
Other 27 transitions ($\leq$3 samples each) & 37 \\
\midrule
Total & 174 \\
\bottomrule
\end{tabular}
\caption{Interventions that change the scene type.}
\label{tab:scene_transitions}
\end{table}

\section{Judges}
\label{sec:supp_judges}

\paragraph{Official judge.}
The official judge is DeepSeek V4.1 Flash, served by one fixed provider with temperature 0 and
a fixed seed. Each call receives the Before, the edited image, and all checklist questions of
one task in the prompt below; the reply is read as JSON, and a question left unanswered counts
as \emph{no}. When the questions name boxes, the prompt adds: ``Both images carry the same
numbered yellow boxes; a question that names a box is about the area inside that box.''
\begin{promptquote}
You are checking an edited photo against a list of questions.\\[3pt]
Image 1 is the BEFORE photo of a place. Image 2 is an edited version of that photo, which
should show the same place after a planned change.\\[3pt]
Answer every question with "yes" or "no", judging only what is visible in Image 2 (compared
with Image 1 where the question asks for a comparison). Answer "no" when the thing asked for
is absent, unclear, or only partly there. Ignore image quality, style and small rendering
artefacts unless the question is about them.\\[3pt]
Questions:\\
\{questions\}\\[3pt]
Reply with a JSON object only, one key per question id, e.g.\ \{"c1": "yes", "c2": "no"\}.
\end{promptquote}

\paragraph{Agreement between judges.}
The two other judges, MiMo V2.6 Flash and Qwen3.8 Flash, receive the same prompt, images and
checklists as the official judge, with only the model changed.
\Cref{tab:judge_agreement} compares their answers with those of the official judge question by
question, on the four sets of images of \cref{tab:j1}.
They give the same answer on 85.2--98.1\% of the questions.
A question counts as agreeing only when both judges give the same answer; a question one judge left unanswered counts as a disagreement (for scoring, it counts as \emph{no}).

\begin{table}[t]
  \centering
  \footnotesize
  \setlength{\tabcolsep}{3.5pt}
  \begin{tabular}{@{}lcccc@{}}
    \toprule
    Judge & Identity & Real After & Sunburst & LongCat \\
    \midrule
    MiMo V2.6 Flash & 94.1 & 93.2 & 92.3 & 85.2 \\
    Qwen3.8 Flash & 98.1 & 92.2 & 92.0 & 86.5 \\
    \bottomrule
  \end{tabular}
  \caption{Agreement (\%) of two other judges with the official judge, DeepSeek V4.1 Flash, per question, on four sets of images of \cref{tab:j1}. \emph{Sunburst}: GPT Image~2.6 Sunburst; \emph{LongCat}: LongCat-Image-Edit. Each cell covers every question of the 2,263 tasks.}
  \label{tab:judge_agreement}
\end{table}

\section{Additional Results}
\label{sec:supp_results}

\paragraph{Statistical uncertainty.}
\Cref{tab:ci} gives 95\% intervals from 10,000 bootstrap resamples of the 651 projects; every
system is scored on the same resampled projects, so differences are paired.
Claude Opus~5.5 is separated from GPT-6.1 Sol on Track~1 Exact (+5.7, interval $+3.8$ to $+7.6$)
and on F1 (+1.9, $+1.0$ to $+2.9$).
The gaps the conclusions rest on are separated: the best editor and SenseNova-U1.5 (+6.9
Success, $+4.5$ to $+9.4$), and the reference and the best editor (+11.5, $+8.9$ to $+14.2$).

\begin{table}[t]
  \centering
  \small
  \setlength{\tabcolsep}{3pt}
  \resizebox{\linewidth}{!}{%
  \begin{tabular}{@{}lcc@{}}
    \toprule
    Model & Track~1 Exact & Track~1 F1 \\
    \midrule
    Claude Opus 5.5 & 54.7 [52.5, 57.0] & 80.6 [79.5, 81.7] \\
    GPT-6.1 Sol & 49.1 [46.8, 51.3] & 78.7 [77.6, 79.8] \\
    Muse Ember & 47.7 [45.5, 49.9] & 76.5 [75.4, 77.6] \\
    Claude Haiku 5.5 & 43.1 [40.8, 45.5] & 74.3 [73.0, 75.6] \\
    Muse Glimmer 30B & 42.4 [40.1, 44.8] & 73.8 [72.6, 75.1] \\
    Qwen3.8 27B & 41.9 [39.7, 44.2] & 72.4 [71.1, 73.7] \\
    GPT-6 Luna & 37.8 [35.7, 40.0] & 71.9 [70.7, 73.1] \\
    GLM-5.3 Flash & 35.1 [33.1, 37.2] & 69.5 [68.3, 70.7] \\
    Gemini 3.1 Flash-Lite & 32.7 [30.6, 34.9] & 71.1 [70.0, 72.3] \\
    Qwen3.5 9B & 31.7 [29.8, 33.8] & 67.5 [66.2, 68.7] \\
    MiniMax M3.1 Flash & 31.5 [29.6, 33.6] & 68.7 [67.5, 69.9] \\
    Gemma 4 31B & 27.2 [25.2, 29.2] & 66.9 [65.7, 68.1] \\
    GLM-4.6V Flash & 25.4 [23.5, 27.4] & 61.9 [60.6, 63.1] \\
    \midrule
    Editor & Track~2 Edit & Track~2 Success \\
    \midrule
    GPT Image 2.6 Sunburst & 92.9 [92.2, 93.5] & 67.7 [65.5, 69.9] \\
    SenseNova-U1.5 & 89.4 [88.6, 90.3] & 60.8 [58.5, 63.1] \\
    FLUX.2 klein 4B & 56.4 [55.0, 57.9] & 32.1 [30.1, 34.2] \\
    Qwen-Image 2.1 Turbo & 48.8 [47.9, 49.7] & 30.0 [28.1, 31.8] \\
    Boogu-Image 0.1 Edit Turbo & 48.3 [47.5, 49.2] & 27.4 [25.5, 29.2] \\
    LongCat-Image-Edit & 47.7 [46.4, 49.1] & 17.7 [15.9, 19.5] \\
    Lance 3B & 45.2 [43.9, 46.6] & 10.6 [9.2, 12.0] \\
    OmniGen2 & 39.6 [38.2, 41.0] & 9.2 [7.8, 10.5] \\
    BAGEL 7B MoT & 19.2 [17.9, 20.6] & 2.6 [1.9, 3.3] \\
    \bottomrule
  \end{tabular}}
  \caption{Main results with 95\% bootstrap intervals (\%), from 10,000 resamples of the 651 projects; all systems share the resampled projects.}
  \label{tab:ci}
\end{table}

\paragraph{Track~1 by task.}
Recognition (\Uone) is the easiest task for every model; attribution (\Utwo) and planning
(\Uthree) are lower by up to 25 points of Exact.
Every model answers with an output cap of 32k tokens for reasoning and answer combined; a
reply cut at the cap without an
\texttt{Answer:} line counts as wrong. This happens for 73 of the 3,097 questions (2.4\%) with
Qwen3.8 27B and for 6 with Qwen3.5 9B (of its 21 cut replies, 15 already contain an answer),
and for no other model.

\paragraph{Input ablation.}
The ablation of \cref{tab:input_ablation} reruns Claude Haiku~5.5 on all 3,097 questions.
Without the photos, Exact on \Uone, \Utwo and \Uthree falls to 12.5, 0.0 and 2.2\%, against
5.8, 0.1 and 4.1\% for random answers, and F1 to 12.7, 15.7 and 11.7, against 27.2, 13.2 and
23.1, so F1 even falls below random on \Uone and \Uthree.
The text gives the answer away almost nowhere, so the
change must be read from the photos.
One photo is not enough either: with the Before or the After alone, \Utwo falls from 35.1 to
1.5 and 7.5\% Exact (F1 71.8 to 30.7 and 48.7), and \Uone from 58.4 to 19.8 and 36.9\% (F1
83.8 to 50.0 and 70.6); the After carries more than the Before, since it shows the result,
but telling what changed needs both.
Without the brief, \Uone falls by 22.9 points of Exact and 18.9 of F1, and \Uthree by 6.9 and
5.8; the smaller drop for \Uthree shows that part of a plan can be guessed from the place
alone, but not the whole of it.

\paragraph{Track~2 integrity and Success.}
\Cref{tab:integrity_breakdown} breaks the integrity of \cref{tab:track2} down by kind of question.
For FLUX.2, Qwen-Image, Boogu-Image and LongCat, which mostly leave the photo as it is
on \Gtwo, integrity comes almost entirely from what must stay: 91--98\% of the unchanged boxes
are kept and the main landmarks almost always are, but only 21--39\% of the questions on
placement are answered yes, since an edit that adds nothing places no new element where it can
work.
Lance, OmniGen2 and BAGEL change much more of the photo and keep only 58.6, 79.6 and 41.0\% of
the unchanged boxes (main landmarks 84.6, 87.0 and 51.5\%), with 35.5, 30.1 and 33.8\% of the
placement questions answered yes.
The reference rows bound the scores: Identity earns almost no goal credit (edit score 2.9,
Success 0.7), so an editor cannot score by leaving the place as it is, and the Reference
reaches an edit score of 95.1 and a Success of 79.3.

\begin{table}[t]
  \centering
  \small
  \setlength{\tabcolsep}{3pt}
  \resizebox{\linewidth}{!}{%
  \begin{tabular}{@{}l cc ccc@{}}
    \toprule
    & \multicolumn{2}{c}{\Gone Rendering} & \multicolumn{3}{c}{\Gtwo Design} \\
    \cmidrule(lr){2-3}\cmidrule(l){4-6}
    Model & Unchanged & Landmarks & Unchanged & Landmarks & Placement \\
    \midrule
    Identity & 99.9 & 99.9 & 99.2 & 99.9 & 15.7 \\
    Reference & 95.0 & 98.8 & 93.0 & 99.2 & 96.3 \\
    \midrule
    GPT Image 2.6 Sunburst & 96.8 & 99.9 & 86.7 & 99.0 & 97.0 \\
    SenseNova-U1.5 & 95.5 & 99.6 & 86.8 & 98.5 & 91.7 \\
    FLUX.2 klein 4B & 95.5 & 99.1 & 96.7 & 98.8 & 39.2 \\
    Qwen-Image 2.1 Turbo & 97.5 & 99.4 & 97.9 & 99.7 & 21.0 \\
    Boogu-Image 0.1 Edit Turbo & 96.4 & 99.9 & 98.4 & 99.7 & 21.8 \\
    LongCat-Image-Edit & 94.7 & 98.6 & 91.0 & 97.5 & 33.0 \\
    Lance 3B & 90.4 & 96.3 & 58.6 & 84.6 & 35.5 \\
    OmniGen2 & 83.2 & 86.6 & 79.6 & 87.0 & 30.1 \\
    BAGEL 7B MoT & 82.4 & 84.2 & 41.0 & 51.5 & 33.8 \\
    \bottomrule
  \end{tabular}}
  \caption{Track~2 integrity by kind of question (\%), under the official judge: the share of questions answered yes about the unchanged boxes (\emph{Unchanged}), the main landmarks (\emph{Landmarks}) and, on \Gtwo only, the placement of new elements (\emph{Placement}), averaged over tasks. Integrity in \cref{tab:track2} pools all integrity questions of a task. \emph{Reference}: the real After on \Gone and the reference-guided edit on \Gtwo (\cref{sec:supp_protocol}).}
  \label{tab:integrity_breakdown}
\end{table}

\subsection{Changed area of Track~2 edits}
\label{sec:supp_changed_area}
The checklist tells whether an edit is right; the changed area tells how much of the photo
it changes, whether right or wrong.
It separates an editor that leaves the place as it is from one that changes it in the wrong
way, two failures that both give a low goal score.

\paragraph{Preparation.}
Let $B$ be the Before given to the editor and $X$ the image compared with it: the editor's
output $\hat{A}$, or the real After \Areal as a reference.
$X$ is resized to the size of $B$, both are scaled to a short side of 512 pixels, and both
are smoothed with a Gaussian filter of standard deviation 1.5 pixels, which removes
compression noise and small resampling differences.
Editors often shift the colors of the whole photo without changing its content, so each
color channel $c$ of $X$ is first matched to the mean $\mu$ and standard deviation $\sigma$
of the same channel of $B$:
\begin{equation}
  \tilde{X}_c = \frac{X_c - \mu(X_c)}{\sigma(X_c)}\,\sigma(B_c) + \mu(B_c).
\end{equation}

\paragraph{Changed pixels.}
At each pixel $p$, the difference is the largest absolute difference over the three color
channels, on the 0--255 scale, and a pixel counts as changed when it exceeds a threshold
$\tau = 30$, about 12\% of the range~\cite{radke2005image}:
\begin{equation}
  D(p) = \max_{c \in \{R,G,B\}} \bigl|\tilde{X}_c(p) - B_c(p)\bigr|,
\end{equation}
\begin{equation}
  M(p) = \mathbf{1}\bigl[D(p) > \tau\bigr].
\end{equation}
A shift of the whole photo by one or two pixels leaves thin bands of changed pixels along
every edge (building outlines, road markings, poles), and noise leaves isolated pixels.
Both are removed by a morphological opening~\cite{soille2004morphological}, an erosion
followed by a dilation with a $5 \times 5$ square $S$:
\begin{equation}
  M' = (M \ominus S) \oplus S .
\end{equation}
The erosion keeps a pixel only if every pixel of the square centred on it is changed, so
regions narrower than the square disappear; the dilation then switches on every pixel whose
square contains a kept pixel, so the remaining regions regain their shape.

\paragraph{Changed area.}
The changed area is the share of changed pixels after the opening,
\begin{equation}
  \mathrm{CA}(X; B) = \frac{100}{N} \sum_{p} M'(p),
\end{equation}
with $N$ the number of pixels.
\Cref{tab:track2} reports, per editor, the median over the \Gone tasks and over the \Gtwo
tasks; a median is used because a few outputs that redraw the whole photo would dominate a
mean.

\paragraph{References and checks.}
Two references bound the measure.
The Before against itself after JPEG compression (quality 75) and a shift of one pixel gives
a median of 0.0\% over the 811 samples and at most 0.3\%: re-encoding and small shifts are
not counted as change.
The real After against the Before gives a median of 39.8\% (interquartile range
21.1--64.0\%).
Without color matching, the medians change by at most 4.4 points, except on \Gtwo for BAGEL 7B MoT
(9.7 points) and OmniGen2 (15.9 points), whose outputs shift the colors of the whole photo;
the mean of FLUX.2 klein on \Gtwo also rises from 6.0 to 11.9\%.
We inspected the change maps of the median task and of a random task of each editor: they
cover the added elements (bicycle lanes, plantings, crossings) in the outputs that meet the
objective, and are nearly empty for the outputs that leave the place unchanged.
The changed area measures the amount of change, not its quality: a small but correct
change, such as a sign or a row of bollards, covers few pixels.

\section{Human Study}
\label{sec:human_study}

\paragraph{Track 1 annotators.} We recruited 16 annotators on Prolific from a pool of experts in urban design and planning. All participants gave informed consent before starting the survey and were paid \$28 per hour. Each annotator answered a subset of the 300 questions within 30 minutes, between 12 and 25 questions depending on their length. Every question was answered by one annotator. Because of the cost and length of the study, we did not collect several answers per question.

\paragraph{Question selection.} The 300 questions of \cref{tab:human_subset} were drawn from 20 seeds by a rule fixed in advance, choosing the seed closest to the full benchmark per model and task. They keep its difficulty (mean gap 2.6 points of Exact) and its first three and last two models.

\begin{table}[t]
  \centering
  \footnotesize
  \setlength{\tabcolsep}{2.5pt}
  \resizebox{\linewidth}{!}{%
  \begin{tabular}{@{}lccccc@{}}
    \toprule
    Model & \Uone & \Utwo & \Uthree & Mean & Rank \\
    \midrule
    Claude Opus 5.5 & 69.0 (71.2) & 44.0 (47.2) & 41.0 (45.9) & 51.3 (54.7) & 1/1 \\
    GPT-6.1 Sol & 60.0 (61.2) & 39.0 (43.7) & 46.0 (42.4) & 48.3 (49.1) & 2/2 \\
    Muse Ember & 60.0 (62.0) & 41.0 (41.0) & 42.0 (40.0) & 47.7 (47.7) & 3/3 \\
    Qwen3.8 27B & 59.0 (54.8) & 35.0 (33.7) & 40.0 (37.2) & 44.7 (41.9) & 4/6 \\
    Claude Haiku 5.5 & 50.0 (58.4) & 37.0 (35.1) & 37.0 (35.8) & 41.3 (43.1) & 5/4 \\
    Muse Glimmer 30B & 50.0 (54.0) & 39.0 (35.9) & 32.0 (37.3) & 40.3 (42.4) & 6/5 \\
    GPT-6 Luna & 49.0 (50.5) & 31.0 (28.5) & 32.0 (34.4) & 37.3 (37.8) & 7/7 \\
    Gemini 3.1 Flash-Lite & 49.0 (43.9) & 30.0 (29.3) & 28.0 (24.8) & 35.7 (32.7) & 8/9 \\
    GLM-5.3 Flash & 49.0 (47.7) & 20.0 (25.4) & 33.0 (32.3) & 34.0 (35.1) & 9/8 \\
    MiniMax M3.1 Flash & 42.0 (43.7) & 22.0 (24.6) & 26.0 (26.2) & 30.0 (31.5) & 10/11 \\
    Qwen3.5 9B & 45.0 (44.4) & 19.0 (22.6) & 21.0 (28.1) & 28.3 (31.7) & 11/10 \\
    Gemma 4 31B & 35.0 (37.1) & 19.0 (18.9) & 25.0 (25.5) & 26.3 (27.2) & 12/12 \\
    GLM-4.6V Flash & 28.0 (31.2) & 19.0 (17.9) & 26.0 (27.0) & 24.3 (25.4) & 13/13 \\
    \bottomrule
  \end{tabular}}
  \caption{Exact (\%) of the thirteen MLLMs on the 300-question human-study subset, with the full benchmark in brackets, and their rank on the subset / full benchmark. The subset stays within 2.6 points of the full benchmark on average (\cref{sec:human_study}).}
  \label{tab:human_subset}
\end{table}

\paragraph{Track 2 judge validation.} For Track~2, we test whether the checklist can be answered reliably by an MLLM judge. We asked five human annotators, recruited on Prolific from the same pool, 200 of the yes/no checklist questions and compared their answers with those of the judges (\cref{tab:human_judge_agreement}). The questions are spread over G1 and G2 and over goal and integrity questions, and questions on which the three judges disagree are over-sampled so that hard cases are covered. Annotators saw what the judge sees, namely the Before and the edited image with the same numbered boxes, the question, and the judge's answering rules. All participants gave informed consent and were paid \$26 per hour.

\paragraph{Results.} Two annotators give the same answer on 84.5\% of the questions (Cohen's $\kappa = 0.59$). The official judge, DeepSeek V4.1 Flash, agrees with an annotator just as often (84.5\%) and with the annotators' majority answer on 88.4\% of the questions, and the other judges are within about three points (\cref{tab:human_judge_agreement}). The checklist can therefore be answered by an MLLM judge about as reliably as by a human annotator. The judges answer \emph{yes} somewhat more often than the annotators (80.7--89.2\% vs.\ 77.5\%), which lowers their chance-corrected agreement ($\kappa = 0.35$--$0.50$).

  \begin{table}[t]
    \centering
    \footnotesize
    \setlength{\tabcolsep}{3pt}
    \renewcommand{\arraystretch}{0.95}
    \begin{tabular*}{\linewidth}{@{\extracolsep{\fill}}lcc@{}}
      \toprule
      Rater & Agree.~Human & Agree.~Majority \\
      \midrule
      Human & 84.5 {\scriptsize$\pm$ 4.9} & -- \\
      \midrule
      DeepSeek V4.1 Flash (official) & 84.5 {\scriptsize$\pm$ 4.3} & 88.4 \\
      MiMo V2.6 Flash & 81.4 {\scriptsize$\pm$ 4.5} & 85.0 \\
      Qwen3.8 Flash & 83.7 {\scriptsize$\pm$ 4.1} & 86.2 \\
      Majority of the 3 judges & 84.9 {\scriptsize$\pm$ 4.4} & 88.7 \\
      \bottomrule
    \end{tabular*}
    \caption{Agreement (\%) of the Track~2 judges with five human annotators on 200 checklist questions, weighted to the benchmark. \emph{Agree.~Human} is the mean agreement between two raters, with a 95\% bootstrap interval reported as $\pm$ half-width. \emph{Agree.~Majority} is the agreement with the annotators' majority answer for each question.}
    \label{tab:human_judge_agreement}
  \end{table}

\end{document}